\pdfoutput=1

\documentclass{article}

\usepackage[T1]{fontenc}
\usepackage{microtype}
\usepackage{graphicx}
\usepackage{subcaption}
\usepackage{booktabs}
\usepackage{multirow}
\usepackage{array}
\usepackage{xcolor}
\usepackage{pifont}
\usepackage{hyperref}

\usepackage[preprint]{icml2027}

\usepackage{amsmath}
\usepackage{amssymb}
\usepackage{mathtools}
\usepackage{amsthm}
\usepackage[capitalize,noabbrev]{cleveref}

\definecolor{unimsteal}{HTML}{1A7366}
\definecolor{unimsblue}{HTML}{2B5B84}
\definecolor{unimsmuted}{HTML}{94A3B8}
\newcommand{\cmark}{\textcolor{unimsteal}{\ding{51}}}
\newcommand{\xmark}{\textcolor{unimsmuted}{\ding{55}}}
\newcommand{\pmark}{\textcolor{unimsblue}{$\triangle$}}

\icmltitlerunning{UniMS: Unified Bidirectional Modeling of Molecules and Mass Spectra}

\begin{document}

\twocolumn[
\icmltitle{UniMS: Unified Bidirectional Modeling of Molecules and Mass Spectra}

\icmlsetsymbol{equal}{*}

\begin{icmlauthorlist}
\icmlauthor{Yanting Li}{hkust}
\icmlauthor{Lei Wang}{jnu}
\icmlauthor{Wen-Cai Ye}{jnu}
\icmlauthor{Enyan Dai}{hkust}
\icmlauthor{Li Liu}{hkust}
\end{icmlauthorlist}

\icmlaffiliation{hkust}{Hong Kong University of Science and Technology (Guangzhou)}
\icmlaffiliation{jnu}{Jinan University, Guangzhou}
\icmlcorrespondingauthor{Li Liu}{avrillliu@hkust-gz.edu.cn}

\icmlkeywords{Mass Spectrometry, Molecular Structure Elucidation, Unified Multimodal Modeling, De Novo Molecular Generation, Scientific Machine Learning}

\vskip 0.3in
]

\printAffiliationsAndNotice{}

\begin{abstract}
Identifying unknown small molecules from tandem mass spectra and predicting spectra from molecular structures are complementary tasks with conflicting representation requirements: identification benefits from robustness to changing experimental conditions, whereas simulation must capture how collision energy and ionization chemistry alter fragmentation. Existing approaches typically train separate specialist models (often chaining external formula predictors, fingerprint encoders, forward simulators, and generators), limiting information transfer between forward and inverse modeling. We introduce UniMS, a unified bidirectional model that addresses this tension via shared peak-set and molecular-graph Transformers paired with task-specific low-rank adapters. Within one checkpoint and with zero external learned predictors at inference, UniMS performs mass retrieval, formula retrieval, exact-mass forward simulation, and database-free \emph{de novo} generation both with and without a known chemical formula. Its internal forward simulator closes the loop between forward and inverse modeling: the same simulator generates synthetic exact-mass training spectra for 8.9 million unlabeled molecules and verifies candidate structures at inference alongside peak--atom alignment and an embedded Set-Transformer ranker. On MassSpecGym, UniMS reaches 20.35\% Top-10 known-formula and 12.90\% Top-10 unknown-formula \emph{de novo} accuracy, 57.44\% full-test mass retrieval Hit@1, and 0.5447 Jensen--Shannon similarity on the simulation challenge, advancing retrieval, leading distribution agreement, and setting new state of the art for database-free structure elucidation. Code is available at \url{https://github.com/Lee612-1/UniMS}.
\end{abstract}

\section{Introduction}
\label{sec:intro}

Determining the chemical structure of an unknown small molecule from a tandem mass spectrum (MS/MS) is a central problem in metabolomics, natural-product discovery, and drug development \citep{wang2016gnps}. In MS/MS, a mass spectrometer ionizes an intact molecule by attaching a charged ion (an \emph{adduct}, typically a proton $\text{[M+H]}^+$ or sodium ion $\text{[M+Na]}^+$), records this \emph{precursor ion} mass, and collides it with inert gas at a chosen \emph{collision energy} (CE), cleaving bonds into a sparse spectrum of fragment \emph{mass-to-charge ratios} ($m/z$) and relative intensities.

Because fragmentation maps a molecular graph to a spectrum while elucidation seeks the reverse mapping, computational mass spectrometry spans four coupled tasks: (1) \emph{mass retrieval}, identifying the true 2D molecular graph from a library matching the precursor mass; (2) \emph{formula retrieval}, distinguishing the true structure among candidates sharing the same chemical formula (identical element counts, e.g., $\mathrm{C_8H_{10}N_4O_2}$, but different bond connectivity, termed \emph{structural isomers}); (3) \emph{forward simulation}, predicting the MS/MS spectrum from a molecular graph, adduct, and CE; and (4) \emph{de novo generation}, proposing the molecule from scratch when absent from libraries, either with a known formula (Known-F) or from mass and spectrum alone (Unknown-F).

\begin{figure*}[t]
\centering
\includegraphics[width=0.84\textwidth]{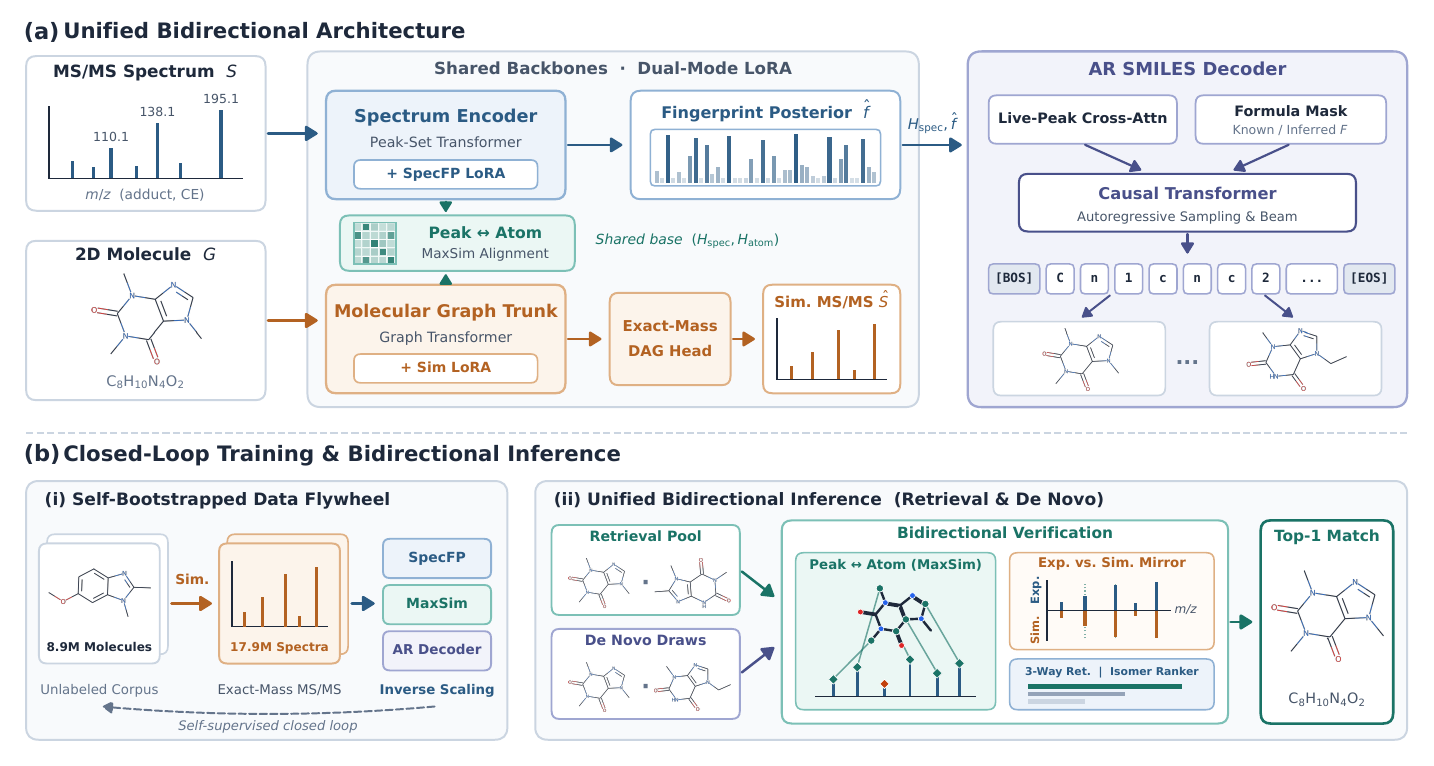}
\caption{\textbf{Overview of UniMS.} \textbf{(a) Architecture:} Shared peak-set spectral and graph molecular Transformers align peaks and atoms on base weights (\emph{Peak$\leftrightarrow$Atom MaxSim}), while task-routed \emph{Dual-Mode LoRA} adapters branch into inverse fingerprint estimation ($\hat{f}$) and forward exact-mass simulation ($\hat{S}$). A formula-constrained causal SMILES decoder cross-attends to base peak embeddings ($H_{\mathrm{spec}}$) and $\hat{f}$. \textbf{(b) Closed-Loop Training \& Inference (illustrative isomers/spectra):} The simulator synthesizes training spectra for unlabeled molecules; at test time, retrieval fuses three signals while \emph{de novo} candidates are reranked via peak--atom alignment, mirror simulation, fingerprint agreement, and an embedded Set-Transformer.}
\label{fig:hero}
\vskip -0.1in
\end{figure*}

Two learning obstacles have kept a single model from supporting all four tasks effectively. First, consider two spectra of the same molecule acquired at 15 and 60\,eV (electronvolts). A retrieval model must recognize both spectra as the same molecule despite sharp intensity shifts, whereas a forward simulator must predict how collision energy and adduct chemistry redistribute those peaks. This \emph{invariance--sensitivity tension} creates a structural conflict in shared weights: naively optimizing both objectives through identical parameters degrades retrieval robustness, whereas training isolated models forfeits cross-task transfer. Second, inverse identification faces severe \emph{structural-isomer ambiguity}: a chemical formula fixes atom counts while leaving connectivity unspecified, admitting thousands of valid graphs. Because distinct bond topologies cleave along different pathways, a one-way generator frequently ranks plausible formula-matching decoys above the true molecule unless candidates are checked against forward fragmentation predictions.

As summarized in \cref{tab:capability}, existing systems work around these challenges by specializing narrowly or chaining external tools. Dedicated retrieval encoders such as MIST \citep{goldman2023mist}, JESTR \citep{kalia2025jestr}, and FLARE \citep{chen2026flare} cannot simulate spectra or generate unseen structures. Forward simulators such as FraGNNet \citep{young2024fragnnet}, ICEBERG \citep{wang2025iceberg_msg}, and GLACIER \citep{wang2026glacier} cannot synthesize novel molecules and focus primarily on annotated-CE $\text{[M+H]}^+$ spectra. Leading database-free \emph{de novo} pipelines, such as DiffMS \citep{bohde2025diffms}, FRIGID \citep{bohde2026frigid}, and MS-GPT \citep{zhao2026msgpt}, chain separate external models for fingerprint encoding, formula inference (SIRIUS or MIST-CF), decoding, and optional simulation.

\begin{table*}[t]
\centering
\caption{\textbf{Capability comparison across representative MS/MS systems.} Prior approaches target a single task family or chain separate learned tools / reference databases (SIRIUS, MIST, MIST-CF, GLACIER, ICEBERG, PubChem). \textbf{Unified 4-Task}: single model natively supporting retrieval, simulation, and Known/Unknown-F \emph{de novo} generation; \textbf{Zero Ext.\ Predictors}: no external learned formula, fingerprint, or simulation model at inference (\cmark: native support; \pmark: indirect, database-seeded, or external-tool dependent; \xmark: unsupported).}
\label{tab:capability}
\vskip 0.04in
\setlength{\tabcolsep}{4.2pt}
\renewcommand{\arraystretch}{0.95}
\resizebox{\textwidth}{!}{%
\scriptsize
\begin{tabular}{@{}l c c c c c c c c@{}}
\toprule
\textbf{Method} & \textbf{Unified} & \textbf{Zero Ext.} & \textbf{Mass} & \textbf{Formula} & \textbf{Forward} & \textbf{\emph{De Novo}} & \textbf{\emph{De Novo}} & \textbf{Bidirectional} \\
 & \textbf{4-Task} & \textbf{Predictors} & \textbf{Retrieval} & \textbf{Retrieval} & \textbf{Simulation} & \textbf{(Known-F)} & \textbf{(Unknown-F)} & \textbf{Verification} \\
\midrule
SIRIUS / CSI:FingerID \citep{duhrkop2019sirius} & \xmark & \xmark & \cmark & \cmark & \xmark & \xmark & \xmark & \xmark \\
MIST \citep{goldman2023mist} & \xmark & \xmark & \cmark & \cmark & \xmark & \xmark & \xmark & \xmark \\
ESP \citep{li2024esp} & \xmark & \cmark & \cmark & \cmark & \cmark & \xmark & \xmark & \xmark \\
JESTR \citep{kalia2025jestr} / FLARE \citep{chen2026flare} & \xmark & \cmark & \cmark & \cmark & \xmark & \xmark & \xmark & \xmark \\
DreaMS \citep{bushuiev2025dreams} & \xmark & \cmark & \pmark & \pmark & \xmark & \xmark & \xmark & \xmark \\
FraGNNet \citep{young2024fragnnet} / FIORA \citep{nowatzky2025fiora} & \xmark & \cmark & \pmark & \pmark & \cmark & \xmark & \xmark & \xmark \\
ICEBERG \citep{wang2025iceberg_msg} / GLACIER \citep{wang2026glacier} & \xmark & \cmark & \pmark & \pmark & \cmark & \xmark & \xmark & \xmark \\
MADGEN \citep{wang2025madgen} / MSAnchor \citep{qin2026msanchor} & \xmark & \pmark & \xmark & \xmark & \xmark & \cmark & \xmark & \xmark \\
FOAM \citep{manjrekar2026foam} / GEMS \citep{acikalin2026gems} & \xmark & \xmark & \xmark & \xmark & \xmark & \pmark\,(DB) & \xmark & \pmark\,(ext.) \\
DiffMS \citep{bohde2025diffms} / MS-BART \citep{han2025msbart} & \xmark & \xmark & \xmark & \xmark & \xmark & \cmark & \pmark\,(ext.) & \xmark \\
FRIGID \citep{bohde2026frigid} & \xmark & \xmark & \xmark & \xmark & \xmark & \cmark & \pmark\,(ext.) & \pmark\,(ext.) \\
MS-GPT \citep{zhao2026msgpt} & \xmark & \xmark & \xmark & \xmark & \xmark & \cmark & \pmark\,(ext.) & \xmark \\
\midrule
\textbf{UniMS (Ours)} & \cmark & \cmark & \cmark & \cmark & \cmark & \cmark & \cmark & \cmark \\
\bottomrule
\end{tabular}}
\vskip -0.1in
\end{table*}

This raises a central question: \emph{can a single model learn both directions of the molecule--spectrum mapping while accommodating their conflicting representation requirements?} We answer affirmatively with UniMS (\cref{fig:hero}), a unified bidirectional model operating without external learned predictors at inference through two coupled designs.

\textbf{Dual-Mode Adaptation for Invariance vs.\ Sensitivity.}
Shared peak-set and molecular-graph Transformers learn fine-grained peak--atom alignment (\emph{MaxSim}) on base weights, while two lightweight task-routed low-rank adapters (\emph{Dual-Mode LoRA}) isolate fingerprint estimation and exact-mass simulation, preserving base retrieval identically when disabled.

\textbf{Closed-Loop Supervision and Verification.}
Unifying both directions lets the same internal simulator serve training and inference: it synthesizes 17.9M exact-mass spectra across 8.9M unlabeled molecules, scaling inverse learning well beyond scarce experimental libraries ($\sim$23k molecules), and re-enters at test time with peak--atom alignment, fingerprint agreement, and an embedded Set-Transformer ranker to resolve isomers across retrieval and Known-F/Unknown-F \emph{de novo} elucidation.

Evaluated on the out-of-distribution MassSpecGym benchmark \citep{bushuiev2024massspecgym}, a single UniMS checkpoint leads full-test and challenge retrieval Hit@1/Hit@5, achieves the highest reported forward-simulation Jensen--Shannon similarity while extending natively to unannotated-CE and $\text{[M+Na]}^+$ spectra, and sets new state of the art for database-free Known-F and Unknown-F \emph{de novo} identification on a single GPU.

\section{Related Work}
\label{sec:related}

\textbf{Spectral Retrieval and Molecular Representations.}
Classical tools build fragmentation trees or predict fingerprints from MS/MS peaks, including CSI:FingerID and SIRIUS \citep{duhrkop2015csifingerid,duhrkop2019sirius}, MetFrag \citep{ruttkies2016metfrag}, MS-FINDER \citep{tsugawa2016msfinder}, ZODIAC \citep{ludwig2020zodiac}, CANOPUS \citep{duhrkop2021canopus}, and BUDDY \citep{xing2023buddy}, whereas library-search models learn spectrum embeddings \citep{huber2021spec2vec,huber2021ms2deepscore,dejonge2023ms2query,bushuiev2025dreams}. Neural retrieval models regress Extended-Connectivity Fingerprints (ECFP4, binary vectors encoding circular atom neighborhoods; \citealt{rogers2010ecfp}) via formula transformers (MIST, \citealt{goldman2023mist}), rank formulas (MIST-CF, \citealt{goldman2024mistcf}), or align spectra and molecules contrastively \citep{radford2021clip}, as in ESP \citep{li2024esp}, JESTR \citep{kalia2025jestr}, and token-aligned FLARE \citep{chen2026flare}. Inspired by ColBERT \citep{khattab2020colbert}, UniMS pairs token-level peak--atom alignment directly with internal forward simulation inside one self-contained model.

\textbf{Forward Spectrum Simulation.}
Forward simulators map 2D graphs to MS/MS spectra, spanning combinatorial fragmentation (CFM-ID, \citealt{wang2021cfmid}), binned predictors (NEIMS, \citealt{wei2019neims}; GRAFF-MS, \citealt{murphy2023graffms}; MassFormer, \citealt{young2024massformer}), subformula trees (SCARF, \citealt{goldman2023scarf}), and explicit bond-cleavage graph models with hydrogen shifts: FraGNNet \citep{young2024fragnnet}, FIORA \citep{nowatzky2025fiora}, MARASON \citep{wang2025marason}, two-stage ICEBERG \citep{goldman2024iceberg,wang2025iceberg_msg}, and single-stage GLACIER \citep{wang2026glacier}. Building on exact-mass bond-cleavage graphs and hydrogen-shift modeling \citep{goldman2024iceberg,wang2025iceberg_msg}, UniMS embeds deterministic capped single-stage enumeration with multi-adduct and unannotated-CE conditioning inside a shared adapter serving both simulation and verification.

\textbf{\emph{De Novo} Elucidation and Multimodal Routing.}
To identify novel compounds outside reference databases \citep{irwin2020zinc20,sorokina2021coconut,kim2023pubchem,zdrazil2024chembl}, database-free generators decode molecular strings (SMILES, \citealt{weininger1988smiles}; SAFE, \citealt{noutahi2024safe}) or graphs directly from spectra or predicted fingerprints \citep{le2020neuraldecipher,stravs2022msnovelist,litsa2023spec2mol,elser2023mass2smiles,ucak2023molforge,mismetti2025testtime}. DiffMS \citep{bohde2025diffms} established formula-constrained graph diffusion with fingerprint-conditioned molecular pretraining; subsequent methods explore scaffold-guided decoding (MADGEN, \citealt{wang2025madgen}; MSAnchor, \citealt{qin2026msanchor}), MIST-conditioned sequence modeling (MS-BART, \citealt{han2025msbart}), masked diffusion with external ICEBERG reranking (FRIGID, \citealt{bohde2026frigid}), and multi-density fingerprint querying of a SAFE language model (MS-GPT, \citealt{zhao2026msgpt}). A complementary line seeds iterative editing from PubChem candidate pools (FOAM, \citealt{manjrekar2026foam}; GEMS, \citealt{acikalin2026gems}). Drawing on parameter-isolated adaptation \citep{hu2022lora,liang2024mot} and permutation-equivariant set ranking \citep{cao2007listnet,lee2019settransformer}, UniMS unifies internal formula inference, live peak-conditioned generation, simulator-generated supervision, and joint candidate reranking inside one database-free checkpoint.

\section{Methodology}
\label{sec:method}

UniMS integrates shared token-level encoders for spectra and molecular graphs, task-specific low-rank adapters, and bidirectional candidate verification. During training, its forward simulator synthesizes supervision over unlabeled molecules; at inference, it simulates candidate spectra to verify structural hypotheses.

\subsection{Problem Formulation}
\label{sec:method_form}

An MS/MS spectrum $S = (\{(m_p, I_p)\}_{p=1}^{P}, m_{\mathrm{pre}}, a, e, c)$ consists of $P$ peaks with exact $m/z$ $m_p$ and normalized intensity $I_p \in (0, 1]$, precursor $m_{\mathrm{pre}}$, adduct $a \in \{\text{[M+H]}^+, \text{[M+Na]}^+\}$, optional CE $e$ (missing-CE token when unannotated), and instrument $c$. A candidate molecule is represented by its 2D graph $G = (\mathcal{V}, \mathcal{E})$ with $H = |\mathcal{V}|$ non-hydrogen (\emph{heavy}) atoms, formula vector $F \in \mathbb{Z}_{\ge 0}^{|\mathcal{A}|}$ (masked when unknown), canonical SMILES $y = (y_1, \dots, y_L)$, and 4,096-bit ECFP4 fingerprint $f \in \{0,1\}^{4096}$. One shared parameter set $\Theta$ parameterizes all four tasks jointly (full architecture and training details in \cref{app:arch}):
\begin{equation}
\label{eq:unified}
\begin{aligned}
s_{\mathrm{ret}}(S, G),\quad \hat{f}_j &= P_\Theta(f_j = 1 \mid S, F), \\
\hat{S} = g_\Theta(G, a, e, c),\quad &p_\Theta(y \mid S, \hat{f}, F).
\end{aligned}
\end{equation}

\subsection{Shared Representations and Task-Specific Adaptation}
\label{sec:method_hubs}

\textbf{Token-Level Spectral and Molecular Backbones.}
Global pooling discards which fragment peaks correspond to which substructures, so UniMS encodes both modalities at token resolution. The Peak-Set Spectrum Encoder treats the intact precursor ($p=0$) and up to $P \le 127$ fragment peaks as an unordered set of tokens embedded with multi-scale Fourier features of $m_p$, $\sqrt{I_p}$, precursor mass offset, adduct, instrument, and collision energy. Its Transformer layers include a learned pairwise attention bias over exact mass differences $|m_i - m_j|$, enabling attention heads to detect diagnostic \emph{neutral losses} (uncharged fragments lost between two peaks, such as $\mathrm{H_2O}$ at 18.0106\,Da). Whenever a formula $F$ is supplied or hypothesized, an internal gated subformula module enriches peak tokens with exact-mass subformula features without external tools, yielding per-peak embeddings $H_{\mathrm{spec}} \in \mathbb{R}^{(P+1)\times d}$ alongside auxiliary soft element-count heads for formula-blind inference.

In parallel, the Molecular Graph Trunk is a Graphormer-style Transformer \citep{ying2021graphormer} encoding each heavy atom with element, hybridization, aromaticity, formal charge, ring membership, shortest-path distance bias, and bond-order bias to produce per-atom embeddings $H_{\mathrm{atom}} \in \mathbb{R}^{H\times d}$. Normalized projections $Z_S = \{u_p\}_{p=0}^{P}$ and $Z_G = \{v_k\}_{k=1}^{H}$ compute bidirectional late interaction (Peak$\leftrightarrow$Atom MaxSim; \citealt{khattab2020colbert}), where each peak matches its closest atom and each atom matches its closest peak:
\begin{equation}
\label{eq:maxsim}
\begin{aligned}
s_{\mathrm{MS}}(S, G) &= \tfrac{1}{2(P+1)}\!\sum_{p=0}^{P}\max_{k} u_p^\top v_k \\
&\quad + \tfrac{1}{2H}\!\sum_{k=1}^{H}\max_{p} v_k^\top u_p.
\end{aligned}
\end{equation}
Trained with pair-level symmetric InfoNCE masking off-diagonal molecules sharing the same 2D bond connectivity (InChIKey-14, a 14-character connectivity hash ignoring 3D stereochemistry; \citealt{heller2015inchi}) alongside mass-matched hard decoys, \cref{eq:maxsim} learns chemically interpretable late interaction without requiring ground-truth fragment-mask labels, while supporting millisecond candidate indexing.

\textbf{Task-Specific Low-Rank Adaptation.}
Because retrieval benefits from condition-robust embeddings whereas forward simulation must reflect how collision energy and adduct chemistry redistribute peak intensities, optimizing both objectives through identical parameters induces representational conflict. UniMS decouples these competing objectives by dedicating the base encoders to Peak$\leftrightarrow$Atom alignment while routing two compact, independently toggled low-rank adapters \citep{hu2022lora}: \emph{SpecFP LoRA} in the spectrum encoder activates exclusively for $\hat{f}$, and \emph{Sim LoRA} in the molecular graph trunk activates exclusively for forward simulation. After base encoders converge on Peak$\leftrightarrow$Atom alignment, they remain fixed while \emph{Sim LoRA} + simulator, \emph{SpecFP LoRA} + fingerprint bridge, SMILES decoder, and isomer ranker are calibrated in turn (\cref{app:arch}); disabling both adapters preserves base retrieval identically for any fixed input while granting simulation full acquisition sensitivity (\cref{app:synergy}).

\subsection{Exact-Mass Forward Simulation}
\label{sec:method_sim}

Modeling cleavage directly over enumerated bond-cleavage subgraphs preserves exact fragment masses without fixed-bin quantization blur or two-stage tree latency. Using RDKit \citep{landrum2024rdkit}, UniMS deterministically enumerates connected subgraphs from up to three bond cuts (capped at 384 fragments), retaining exact monoisotopic masses and pairwise directed acyclic graph (DAG) containment features (subset indicators, atom-set Jaccard overlap, and mass difference). Under active \emph{Sim LoRA}, atom embeddings are pooled per fragment, conditioned on adduct $a$, instrument $c$, and binned/Fourier-encoded collision energy $e$ (with learned missing-CE conditioning), and refined by a 6-layer Fragment-DAG Transformer. One forward pass predicts intensities across hydrogen-shift channels $\delta_H \in \{-6,\dots,+6\}$; graph-derived exact fragment masses are subsequently binned onto a 0.01\,Da grid for spectral scoring. To discourage trivially matching only the precursor ion under sparse $\text{[M+Na]}^+$ or missing-CE spectra, we train across all adducts with composite cosine, square-root cosine, Jensen--Shannon, and precursor-excluded cosine losses (\cref{app:arch}; enumeration coverage limits are analyzed in \cref{app:ablations}).

\subsection{Inverse Molecular Identification}
\label{sec:method_inv}

\textbf{Multi-Signal Retrieval.}
Over candidate libraries (up to 256 molecules per query), pre-indexed Peak$\leftrightarrow$Atom MaxSim shortlists the Top-32 (mass retrieval) or Top-64 (formula retrieval) candidates. In mass retrieval, the spectrum encoder runs strictly formula-blind without ground-truth or predicted query formula inputs across MaxSim, SpecFP, and simulation scoring, whereas formula retrieval activates internal subformula peak features using the task-provided query formula shared by all candidates. UniMS simulates exact-mass spectra online for shortlisted molecules via \emph{Sim LoRA}, standardizes each signal within the shortlist ($\tilde{s}$), and fuses all three internal modalities:
\begin{equation}
\label{eq:3way}
\begin{aligned}
s_{\mathrm{3way}}(S, G) &= (1{-}\beta)\alpha_{\mathrm{ret}}\,\tilde{s}_{\mathrm{MS}} \\
&\quad + (1{-}\beta)(1{-}\alpha_{\mathrm{ret}})\,\tilde{s}_{\mathrm{Sim}} + \beta\,\tilde{s}_{\mathrm{FP}},
\end{aligned}
\end{equation}
with validation-selected weights $(\alpha_{\mathrm{ret}}, \beta) = (0.65, 0.35)$ for mass retrieval and $(0.55, 0.45)$ for formula retrieval.

\textbf{Peak-Conditioned Molecular Generation.}
Decoding solely from fingerprints discards exact fragment masses and neutral losses once a spectrum is compressed into a binary vector. UniMS decodes canonical 2D SMILES with a causal rotary-embedding Transformer \citep{su2024roformer} conditioned on formula $F$, fingerprint tokens from $\hat{f}$, and zero-initialized gated cross-attention to base peak embeddings $H_{\mathrm{spec}}$, preserving pretrained molecular syntax initially while exposing fragment masses during fine-tuning. To bridge binary-to-posterior fingerprint mismatch, UniMS queries 16 active-bit density views \citep{zhao2026msgpt}: 15 binary bands around $k^*(H) = 1.244 H + 10.64$ plus one continuous $\hat{f}$ view. Vectorized GPU masks enforce heavy-atom budgets against $F$, balanced parentheses, and ring-closure parity, while grouped KV-caching shares cross-attention prefix states across draws (\cref{app:cases}). Known-F combines 512 stochastic draws with $2 \times 16$ formula-constrained beams (544 nominal proposals).

\textbf{Internal Formula Inference.}
When $F$ is unknown, base-encoder element-count predictions guide an exact-mass solver enumerating up to Top-5 valid formulas within $\max(0.01\,\mathrm{Da}, 15\,\mathrm{ppm})$ of $(m_{\mathrm{pre}}, a)$ under valence and integer ring-and-double-bond equivalent (RDBE) rules. Each hypothesis $F_h$ is reweighted by subformula-explained intensity ($s_{\mathrm{head}}(F_h) + 2.0\,\mathrm{ExplInt}(S, F_h)$) to form $p(F_h \mid S)$, re-encoded for subformula features, allocated draws proportionally, and passed to ranking via $\log p(F_h \mid S)$ (\cref{app:arch}).

\begin{table*}[t]
\centering
\caption{\textbf{\emph{De novo} structure elucidation on all 17,556 MassSpecGym test spectra.} Top: database-free Known-Formula (Known-F); middle: PubChem-seeded editing reference (see text for GEMS); bottom: Unknown-Formula (Unknown-F). Baseline figures follow primary revised evaluations \citep{bohde2026frigid,zhao2026msgpt,liu2026massspecgymwild}; $B$ denotes MS-GPT's generation budget; $\dagger$ denotes revised MolForge results. Bolding in database-free sections follows unrounded values.}
\label{tab:denovo}
\vskip 0.03in
\setlength{\tabcolsep}{3.8pt}
\renewcommand{\arraystretch}{0.91}
\resizebox{\textwidth}{!}{%
\scriptsize
\begin{tabular}{@{}l l c c c c c c@{}}
\toprule
\multirow{2}{*}{\textbf{Model}} & \multirow{2}{*}{\textbf{External Predictors / DB}} & \multicolumn{3}{c}{\textbf{Top-1}} & \multicolumn{3}{c}{\textbf{Top-10}} \\
\cmidrule(lr){3-5}\cmidrule(lr){6-8}
 & & \textbf{Acc (\%) $\uparrow$} & \textbf{MCES $\downarrow$} & \textbf{Tanimoto $\uparrow$} & \textbf{Acc (\%) $\uparrow$} & \textbf{MCES $\downarrow$} & \textbf{Tanimoto $\uparrow$} \\
\midrule
\multicolumn{8}{@{}l}{\textit{\textbf{Known-Formula De Novo --- Database-Free Methods (All 17,556 Test Spectra)}}} \\
Spec2Mol \citep{litsa2023spec2mol} & None & 0.00 & 36.78 & 0.12 & 0.00 & 36.02 & 0.16 \\
MIST + MSNovelist \citep{stravs2022msnovelist} & MIST & 0.00 & 39.84 & 0.06 & 0.00 & 18.83 & 0.15 \\
MIST + Neuraldecipher \citep{le2020neuraldecipher} & MIST & 0.00 & 22.93 & 0.14 & 0.00 & 21.76 & 0.16 \\
MS-BART \citep{han2025msbart} & MIST & 1.26 & 16.47 & 0.23 & 1.28 & 15.12 & 0.28 \\
MADGEN \citep{wang2025madgen} & Scaffold DB & 1.31 & 27.47 & 0.20 & 1.54 & 16.84 & 0.26 \\
DiffMS \citep{bohde2025diffms} & MIST & 2.30 & 13.96 & 0.28 & 4.25 & 11.68 & 0.39 \\
MIST + MolForge$^\dagger$ \citep{ucak2023molforge} & MIST & 3.29 & 31.77 & 0.31 & 5.65 & 16.67 & 0.40 \\
FRIGID \citep{bohde2026frigid} & MIST + ICEBERG & 9.05 & 12.60 & 0.39 & 12.23 & 11.41 & 0.43 \\
MS-GPT ($B=100$) \citep{zhao2026msgpt} & MIST & 10.22 & 12.09 & 0.39 & 13.21 & 10.55 & 0.45 \\
MS-GPT ($B=500$) \citep{zhao2026msgpt} & MIST & 10.67 & --- & --- & 14.70 & --- & --- \\
MS-GPT ($B=1000$) \citep{zhao2026msgpt} & MIST & 10.75 & --- & --- & 15.07 & --- & --- \\
\cmidrule(lr){1-8}
UniMS (Pure AR) & None & 9.79 & 12.44 & 0.37 & 19.16 & 10.06 & 0.48 \\
UniMS (+ Linear Verifier) & None & 10.82 & 12.11 & 0.39 & 19.77 & 9.91 & 0.49 \\
\textbf{UniMS (Full, Embedded Ranker)} & \textbf{None} & \textbf{11.89} & \textbf{11.79} & \textbf{0.40} & \textbf{20.35} & \textbf{9.75} & \textbf{0.50} \\
\addlinespace[2pt]
\midrule
\multicolumn{8}{@{}l}{\textit{\textbf{Database-Initialized Editing Reference (Uses PubChem Candidate Seeds)}}} \\
FOAM \citep{manjrekar2026foam} & DiffMS + PubChem + Sim & 1.50 & 12.21 & 0.35 & 10.28 & 6.06 & 0.53 \\
\addlinespace[2pt]
\midrule
\multicolumn{8}{@{}l}{\textit{\textbf{Unknown-Formula De Novo (All 17,556 Test Spectra, No Ground-Truth Formula)}}} \\
MS-GPT + MIST-CF (Top-5) \citep{zhao2026msgpt} & MIST + MIST-CF & 6.83 & 29.34 & 0.25 & 8.58 & 22.78 & 0.32 \\
\cmidrule(lr){1-8}
UniMS (Pure AR) & None & 6.11 & 17.90 & 0.29 & 12.33 & 14.16 & 0.39 \\
UniMS (+ Linear Verifier) & None & 6.93 & \textbf{17.35} & 0.31 & 12.59 & 14.14 & 0.40 \\
\textbf{UniMS (Full, Embedded Ranker)} & \textbf{None} & \textbf{7.47} & 17.47 & \textbf{0.31} & \textbf{12.90} & \textbf{13.88} & \textbf{0.40} \\
\bottomrule
\end{tabular}}
\vskip -0.1in
\end{table*}

\subsection{Closed-Loop Supervision and Bidirectional Verification}
\label{sec:method_synergy}

\textbf{Simulator-Generated Supervision.}
Public experimental MS/MS libraries contain only $\sim$23k unique training molecules, limiting inverse generalization to unseen chemical scaffolds. Using its internal forward simulator, UniMS synthesizes a pool of 17.9M exact-mass spectra across 8.9M unlabeled molecules strictly disjoint in RDKit InChIKey-14 from all validation and test splits (\cref{app:provenance}). Training retrieval encoders, fingerprint adapters, and full-parameter peak-conditioned decoding on this synthetic pool ($\approx 5.12\text{M}$ sampled decoder training draws across 20,000 steps), followed by mixed fine-tuning on measured spectra, expands structural coverage and reduces overfitting to scarce experimental scaffolds while preserving real-spectrum calibration (\cref{app:arch,app:ablations}).

\textbf{Joint Candidate Reranking.}
In \emph{de novo} generation, candidate structures share a chemical formula and often differ only by local functional-group rearrangements, where fixed linear weights cannot evaluate how strongly one isomer explains diagnostic peaks relative to competing pool isomers. After deduplicating proposals and simulating the top $K$ candidates online ($K=24$ Known-F, $K=16$ Unknown-F), UniMS scores up to 32 candidates $\mathcal{C}=\{G_j\}$ with an embedded 0.48M-parameter permutation-equivariant Set-Transformer (\emph{UnifiedIsomerRanker}; \citealt{lee2019settransformer}). Each candidate carries a 92-dimensional feature vector $z_i$ combining autoregressive likelihood, Peak$\leftrightarrow$Atom alignment, forward simulation fidelity (cosine, JS, precursor-excluded cosine, explained intensity), fingerprint agreement, pool consensus, within-pool ranks, and formula prior (\cref{app:arch}). A set-dependent gate $g(\mathcal{C})$ scales a zero-initialized residual $\Delta_\psi$ added to the standardized autoregressive score $s_{\mathrm{base}}(G_i)$:
\begin{equation}
\label{eq:ranker}
s_{\mathrm{rank}}(G_i \mid \mathcal{C}, S) = s_{\mathrm{base}}(G_i) + g(\mathcal{C})\,\Delta_\psi(z_i;\, \{z_j\}).
\end{equation}
Pool-relative candidate features and cross-candidate self-attention jointly contrast competing isomers (a candidate-independent pointwise MLP control is evaluated in \cref{app:unknownf}). Trained via 5-fold molecule-grouped cross-validation strictly on MassSpecGym validation candidates (excluding all test InChIKeys), a single validation-trained model (Fold 1, not an ensemble) is merged into the final checkpoint (\cref{app:unknownf}).

\section{Experiments}
\label{sec:exp}

\subsection{Experimental Setup}
\label{sec:exp_setup}

We evaluate UniMS on MassSpecGym (v1.5; \citealt{bushuiev2024massspecgym}), which enforces out-of-distribution structural separation ($\text{MCES} \ge 10$, zero InChIKey-14 overlap; \citealt{kretschmer2025mces}; see \cref{app:ablations} regarding NPLIB1). The official test split spans 17,556 MS/MS spectra (2,997 canonicalized molecules across $\text{[M+H]}^+$, $\text{[M+Na]}^+$, and annotated/unannotated CE), and \texttt{simulation\_challenge} comprises 9,954 annotated-CE $\text{[M+H]}^+$ spectra. Following \citet{liu2026massspecgymwild}, we verify exact Hill-order formula matching across all 17,556 queries. Exact-match accuracy (Top-1, Top-10, Hit@$K$) uses 2D InChIKey-14, structural similarity uses 2,048-bit Morgan Tanimoto \citep{bajusz2015tanimoto}, and graph edit distance uses MCES@1 / MCES@10 (lower is better; Myopic MCES, threshold 15, stronger-bound CBC, 5.0\,s cap, whereas MS-GPT uses a 600\,s solver cap). Forward simulation is scored by cosine and Jensen--Shannon (JS) similarity. All test metrics originate from one $\sim$850M-parameter checkpoint with zero external learned predictors; bootstrap confidence intervals, paired significance tests, and exact parameter counts appear in \cref{app:arch,app:stratification}.

\subsection{Main Results Across All Four Tasks}
\label{sec:exp_main}

\begin{table*}[t]
\centering
\caption{\textbf{Mass and formula retrieval on MassSpecGym test.} Top: full 17,556-spectrum split (covering all adducts and CE states); bottom: 9,954-spectrum \texttt{simulation\_challenge} subset ($\text{[M+H]}^+$, annotated CE). $^\ast$ICEBERG reports both its leaderboard formula entry and the matched protocol reported alongside GLACIER \citep{wang2026glacier}. One UniMS checkpoint leads all four Hit@1 benchmarks, every Hit@5 comparison, and all challenge Hit@$K$ metrics.}
\label{tab:retrieval}
\vskip 0.03in
\setlength{\tabcolsep}{4.8pt}
\renewcommand{\arraystretch}{0.91}
\resizebox{\textwidth}{!}{%
\scriptsize
\begin{tabular}{@{}l c c c c c c@{}}
\toprule
\multirow{2}{*}{\textbf{Method}} & \multicolumn{3}{c}{\textbf{Mass Retrieval Hit@K (\%) $\uparrow$}} & \multicolumn{3}{c}{\textbf{Formula Retrieval Hit@K (\%) $\uparrow$}} \\
\cmidrule(lr){2-4}\cmidrule(lr){5-7}
 & \textbf{Hit@1} & \textbf{Hit@5} & \textbf{Hit@20} & \textbf{Hit@1} & \textbf{Hit@5} & \textbf{Hit@20} \\
\midrule
\multicolumn{7}{@{}l}{\textit{\textbf{Full Official Test Split (17,556 Spectra: $\text{[M+H]}^+$, $\text{[M+Na]}^+$, Annotated \& Unannotated CE)}}} \\
Random \citep{bushuiev2024massspecgym} & 0.37 & 2.01 & 8.22 & 3.06 & 11.35 & 27.74 \\
DeepSets + Fourier \citep{bushuiev2024massspecgym} & 5.24 & 12.58 & 28.21 & 6.56 & 16.46 & 33.46 \\
ESP \citep{li2024esp} & 10.71 & 24.84 & 42.66 & 11.05 & 27.42 & 52.20 \\
MIST \citep{goldman2023mist} & 14.64 & 34.87 & 59.15 & 9.57 & 22.11 & 41.12 \\
JESTR \citep{kalia2025jestr} & 15.13 & 36.75 & 60.32 & 11.85 & 32.95 & 61.46 \\
FLARE \citep{chen2026flare} & 43.15 & 75.59 & \textbf{92.89} & 22.66 & 50.00 & 75.15 \\
\cmidrule(lr){1-7}
UniMS (Direct MaxSim) & 51.86 & 73.66 & 86.07 & 37.26 & 63.16 & 81.83 \\
UniMS (2-Way: MaxSim + Forward Sim) & 56.48 & 77.05 & 86.71 & 41.11 & 67.77 & 83.49 \\
\textbf{UniMS (3-Way Unified, Full)} & \textbf{57.44} & \textbf{77.38} & 87.65 & \textbf{43.94} & \textbf{69.43} & \textbf{83.79} \\
\midrule
\multicolumn{7}{@{}l}{\textit{\textbf{Official Simulation-Challenge Subset (9,954 $\text{[M+H]}^+$ Spectra with Annotated CE)}}} \\
FFN Fingerprint \citep{bushuiev2024massspecgym} & 8.44 & 21.43 & 38.57 & 7.62 & 22.70 & 44.12 \\
FraGNNet \citep{young2024fragnnet} & 46.64 & 72.56 & 83.58 & 31.93 & 63.20 & 82.70 \\
MARASON \citep{wang2025marason} & --- & --- & --- & 34.03 & 64.04 & 85.39 \\
ICEBERG (matched protocol)$^\ast$ \citep{wang2026glacier} & 63.95 & 83.83 & 92.56 & 44.35 & 73.57 & 89.45 \\
ICEBERG (leaderboard)$^\ast$ \citep{wang2025iceberg_msg} & --- & --- & --- & 45.95 & 75.43 & 91.69 \\
GLACIER \citep{wang2026glacier} & 69.95 & 86.47 & 93.52 & 49.88 & 78.13 & 90.75 \\
\cmidrule(lr){1-7}
UniMS (Direct MaxSim) & 66.91 & 88.80 & 96.46 & 44.60 & 76.39 & 93.48 \\
UniMS (2-Way: MaxSim + Forward Sim) & 72.73 & \textbf{91.91} & 96.89 & 49.77 & 81.53 & \textbf{94.56} \\
\textbf{UniMS (3-Way Unified, Full)} & \textbf{73.68} & 91.84 & \textbf{97.03} & \textbf{51.94} & \textbf{82.88} & 94.42 \\
\bottomrule
\end{tabular}}
\vskip -0.1in
\end{table*}

\textbf{Known-Formula \emph{De Novo} Identification (\cref{tab:denovo}).}
Bidirectional verification substantially improves database-free identification across all 17,556 Known-F test spectra, setting new state of the art on every metric. Pure autoregressive decoding places the true molecule in the raw pool for 22.5\% of spectra and reaches 9.79\% Top-1 / 19.16\% Top-10 (surpassing FRIGID). Linear verification lifts Top-1 to 10.82\%, and the embedded Set-Transformer ranker raises it further to 11.89\% Top-1 and 20.35\% Top-10, converting 52.8\% of pool hits into Rank-1 matches and lowering MCES@10 to 9.75 (vs.\ 10.55 for MS-GPT); molecule-macro Top-1 across all 2,997 unique test molecules rises from 4.77\% to 6.98\% (cluster CIs and paired $p$-values in \cref{app:stratification}). Even against MS-GPT at $B=1000$, UniMS gains +1.14\,pp Top-1 and +5.28\,pp Top-10 with zero external predictors, showing that internal forward verification helps separate formula-identical isomers. Under a distinct database-seeded protocol initialized from PubChem pools, FOAM reaches 0.53 Tanimoto@10 (6.06 MCES@10, 1.50\% Top-1), while GEMS \citep{acikalin2026gems} reports 30.22\% / 41.33\% (23.93\% / 31.75\% excluding seeds with Tanimoto $\ge 0.7$) using PubChem seeds plus MIST.

\begin{figure*}[t]
\centering
\includegraphics[width=0.73\textwidth]{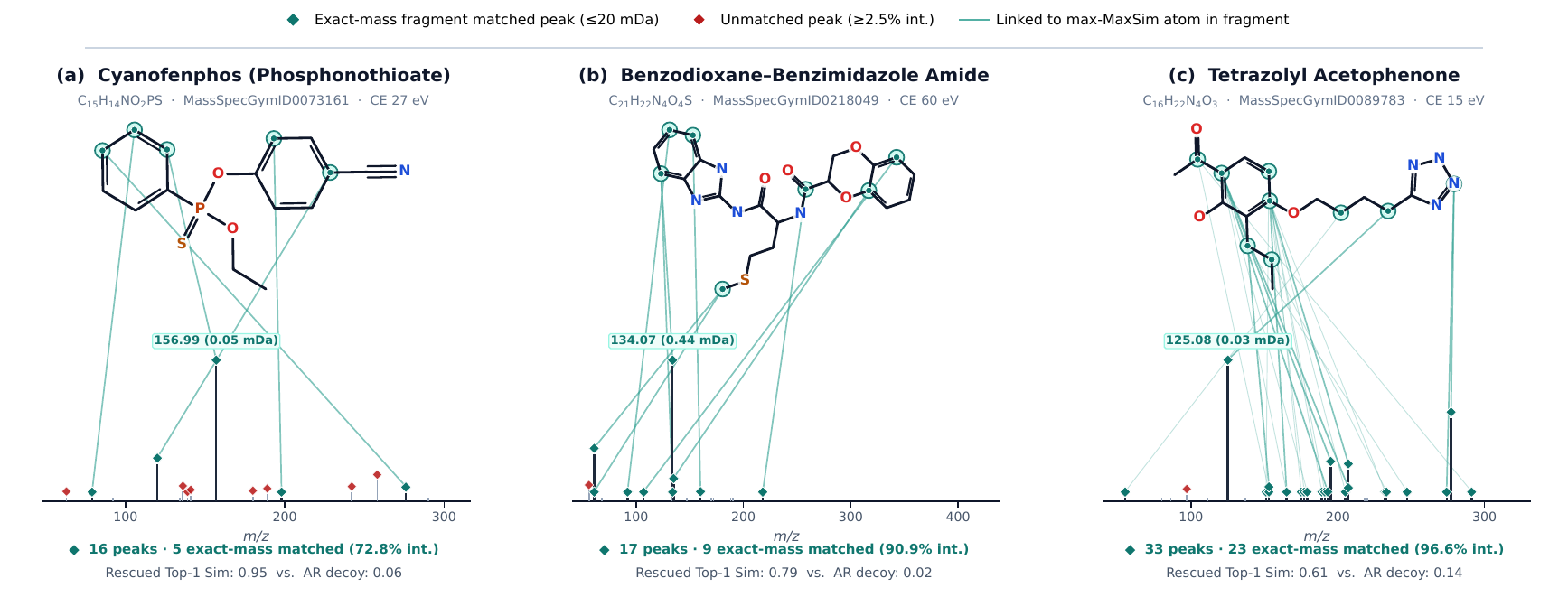}
\caption{\textbf{Peak$\leftrightarrow$Atom alignment and exact-mass matching on three successful reranking examples from MassSpecGym test.} Measured spectra appear below elucidated structures. Teal diamonds mark peaks matched within 20\,mDa to 3-cut exact-mass fragments over non-precursor TIC (linked to the highest-\emph{MaxSim} atom); coral diamonds mark unmatched peaks ($\ge 2.5\%$ intensity). Matched fragments explain 72.8--96.6\% of intensity with strong simulator separation over formula-identical AR decoys (cosine 0.61--0.95 vs.\ 0.02--0.14).}
\label{fig:grounding}
\vskip -0.1in
\end{figure*}

\textbf{Database-Free Generation without Ground-Truth Formulas (\cref{tab:denovo}).}
Internal formula inference reduces dependence on external formula predictors while improving accuracy and structural proximity over MS-GPT + MIST-CF. Full UniMS raises Unknown-F Top-1 from 6.83\% to 7.47\% and Top-10 from 8.58\% to 12.90\% (+4.32\,pp, +50.3\% relative), while lowering MCES@1 from 29.34 to 17.47 and MCES@10 from 22.78 to 13.88 (linear verification achieves slightly lower MCES@1 at 17.35, whereas the Set-Transformer achieves the best exact-match accuracy and lowest MCES@10). Coupling exact-mass enumeration to subformula-explained intensity yields 68.5\% Top-5 formula recall with zero off-formula raw hits (\cref{app:unknownf}).

\begin{table}[t]
\centering
\caption{\textbf{Forward spectrum simulation on MassSpecGym test.} Top: 9,954-spectrum \texttt{simulation\_challenge} ($\text{[M+H]}^+$, annotated CE); bottom: UniMS extended coverage across unannotated-CE and $\text{[M+Na]}^+$ quadrants (17,553 of 17,556 spectra; \cref{app:ablations}).}
\label{tab:simulation}
\vskip 0.03in
\setlength{\tabcolsep}{4.0pt}
\renewcommand{\arraystretch}{0.92}
\resizebox{\columnwidth}{!}{%
\scriptsize
\begin{tabular}{@{}l c c c@{}}
\toprule
\textbf{Method / Quadrant} & \textbf{Cosine $\uparrow$} & \textbf{JS Sim.\ $\uparrow$} & \textbf{No-Prec Cos $\uparrow$} \\
\midrule
\multicolumn{4}{@{}l}{\textit{\textbf{Simulation-Challenge Subset (9,954 $\text{[M+H]}^+$ Spectra, Known CE)}}} \\
Precursor $m/z$ \citep{bushuiev2024massspecgym} & 0.15 & 0.15 & --- \\
GNN \citep{bushuiev2024massspecgym} & 0.19 & 0.20 & --- \\
FFN Fingerprint \citep{bushuiev2024massspecgym} & 0.25 & 0.24 & --- \\
FraGNNet \citep{young2024fragnnet} & 0.52 & 0.47 & --- \\
ICEBERG (matched) \citep{wang2026glacier} & 0.47 & 0.41 & --- \\
ICEBERG (leaderboard) \citep{wang2025iceberg_msg} & \textbf{0.58} & 0.48 & --- \\
GLACIER \citep{wang2026glacier} & \textbf{0.58} & 0.48 & --- \\
\textbf{UniMS (Ours)} & 0.57 & \textbf{0.54} & \textbf{0.54} \\
\midrule
\multicolumn{4}{@{}l}{\textit{\textbf{UniMS Extended Acquisition Quadrants (Zero External Models)}}} \\
$\text{[M+H]}^+$ (CE unannotated, $N=4{,}109$) & 0.27 & 0.23 & 0.25 \\
$\text{[M+Na]}^+$ (all CE, $N=3{,}490$) & 0.28 & 0.25 & 0.20 \\
\bottomrule
\end{tabular}}
\vskip -0.1in
\end{table}

\textbf{Multi-Signal Retrieval Across General and Challenge Splits (\cref{tab:retrieval}).}
One UniMS checkpoint leads all four Hit@1 and Hit@5 benchmarks across both the full 17,556-spectrum split and \texttt{simulation\_challenge} (FLARE retains higher full-split mass Hit@20 at 92.89\%, and augmented MIST reaches 40.31\% formula Hit@1; \citealt{liu2026massspecgymwild}). Direct MaxSim alone surpasses FLARE by +8.7\,pp (mass) and +14.6\,pp (formula) Hit@1; adding online forward simulation adds +3.85 to +5.83\,pp, and SpecFP adds +0.94 to +2.83\,pp, surpassing GLACIER on \texttt{simulation\_challenge} (+3.73\,pp mass, +2.06\,pp formula) while exceeding 97\% and 94\% Hit@20. These monotonic gains reflect clear signal complementarity: MaxSim aligns local peaks to atoms, forward simulation enforces global intensity consistency, and SpecFP supplies dense priors for sparse spectra.

\textbf{Forward Spectrum Simulation (\cref{tab:simulation}).}
On \texttt{simulation\_challenge}, rank-32 \emph{Sim LoRA} + Fragment-DAG reaches the highest reported Jensen--Shannon similarity (0.5447, +0.065 over GLACIER and leaderboard ICEBERG, +0.075 over FraGNNet) with competitive cosine (0.5669 vs.\ 0.58) and 0.5408 precursor-excluded cosine, while extending natively to unannotated-CE $\text{[M+H]}^+$ and $\text{[M+Na]}^+$ spectra with complete prediction coverage (\cref{app:ablations}).

\begin{figure}[t]
\centering
\includegraphics[width=0.77\columnwidth]{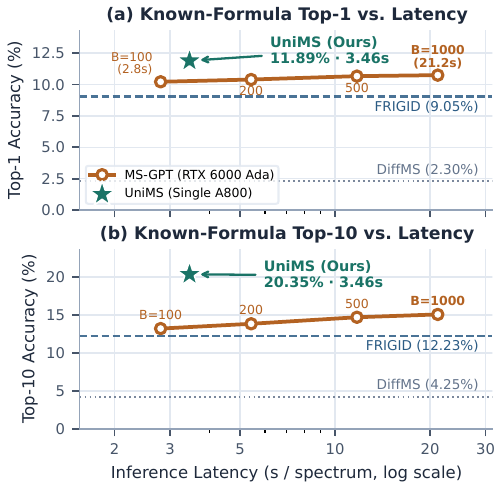}
\caption{\textbf{Same-benchmark accuracy--latency frontier on MassSpecGym Known-F.} UniMS (single A800, batch size 1; 512 draws + $2\times 16$ beams + verification) surpasses MS-GPT (RTX 6000 Ada + 16-core CPU) even at $B=1000$ (21.2\,s) and exceeds FRIGID and DiffMS.}
\label{fig:pareto}
\vskip -0.1in
\end{figure}

\subsection{Verification Analysis, Interpretation, and Efficiency}
\label{sec:exp_analysis}

\textbf{Verification Signal Ablation and Controls.}
Leave-one-out ablations across all 17,556 test spectra (\cref{app:synergy}, \cref{fig:app_synergy}) identify internal forward simulation as the strongest single verification signal: removing it drops linear-verifier Top-1 by $-0.87$\,pp (Known-F) and $-0.44$\,pp (Unknown-F), ahead of MaxSim ($-0.24$\,pp) and SpecFP ($-0.02$\,pp / $-0.09$\,pp). Three controls verify our routing and ranking mechanisms. First, across 1,938 held-out molecules with both low-CE ($\le 20$\,eV) and high-CE ($\ge 40$\,eV) $\text{[M+H]}^+$ spectra (\cref{tab:app_cross_ce}), toggling \emph{SpecFP LoRA} preserves base embeddings identically ($\max|\Delta H_{\mathrm{spec}}|=0.0$), and same-molecule embeddings remain aligned across a 44.4\,eV shift (pooled cosine 0.712 vs.\ 0.296; 44.5\% Top-1 / 66.4\% Top-5 cross-CE self-retrieval). Second, against a parameter-matched, candidate-independent 28-d pointwise MLP (536k params, zero pool context; \cref{tab:ranker_cv}), \emph{UnifiedIsomerRanker} (484k params) wins all 12 metrics across validation CV, Known-F (11.89\% vs.\ 11.54\% Top-1), and Unknown-F (7.47\% vs.\ 7.11\%). Third, under a 1,000-query same-adduct peak-mismatch stress test (36 molecules; true formula fixed, peaks swapped with median $|\Delta m/z|=14.0$\,Da), pool recall drops 58.2\% relative ($54.1\% \to 22.6\%$) and verification reverses sign ($+5.8$\,pp intact vs.\ $-3.9$\,pp ranker / $-5.5$\,pp linear mismatched), confirming active reliance on observed peaks.

\textbf{Fragment-Level Interpretation and Subgroup Performance (\cref{fig:grounding}).}
Pairing learned Peak$\leftrightarrow$Atom alignment with 20\,mDa exact-mass matching provides inspectable structural attributions (reflecting mass compatibility rather than ground-truth cleavage labels). In three successful reranking examples where pure AR initially favored same-formula decoys, verification promotes the true isomer via markedly higher non-precursor intensity coverage and forward cosine: (a) Cyanofenphos (72.8\% TIC, cosine 0.95 vs.\ 0.06), (b) a 30-heavy-atom benzodioxane--benzimidazole amide (90.9\%, 0.79 vs.\ 0.02), and (c) a tetrazolyl acetophenone (96.6\%, 0.61 vs.\ 0.14; three further cases in \cref{app:cases}). Across all five axes in \cref{app:stratification}, \emph{UnifiedIsomerRanker} improves over pure AR on 13/13 subgroups under both settings, reaching 14.10\% / 23.48\% on $\text{[M+H]}^+$ and nearly doubling single-spectrum Top-1 ($2.94\% \to 5.29\%$ Known-F; $1.47\% \to 2.94\%$ Unknown-F). Remaining bottlenecks are sparse $\text{[M+Na]}^+$ fragmentation (2.98\% / 1.00\% Top-1) and Unknown-F formula recall: the true formula is absent from the top five hypotheses for 31.5\% of all queries, accounting for 34.0\% of final Top-1 errors, while 66.0\% arise from generation and ranking failures within recovered formulas.

\textbf{Single-GPU Latency and Efficiency (\cref{fig:pareto}).}
Measured at batch size 1 on a single NVIDIA A800 GPU (\cref{app:cases}), raw-SMILES simulation takes 55.1\,ms (31.0\,ms cached; 3.56\,GB), 3-way mass retrieval (256 candidates, Top-32 online simulation) takes 0.88\,s (4.82\,GB), and Known-F \emph{de novo} finishes in 3.46\,s/spectrum (median 3.38\,s, 6.22\,GB; grouped KV-caching scales 64 $\to$ 512 draws for +0.40\,s). Against MS-GPT (RTX 6000 Ada + 16-core CPU), MS-GPT is faster only at $B=100$ (2.80\,s, 10.22\% / 13.21\%), while $B=500$ (11.73\,s) and $B=1000$ (21.16\,s) are 3.4$\times$ and 6.1$\times$ slower with lower accuracy.

\section{Conclusion}
\label{sec:conclusion}

We introduced UniMS, a unified bidirectional framework for MS/MS forward simulation and inverse molecular identification. Pairing shared token-level encoders with task-routed Dual-Mode LoRA lets one checkpoint perform mass retrieval, formula retrieval, exact-mass simulation, and database-free Known-F and Unknown-F \emph{de novo} elucidation with zero external learned predictors. Closing the forward--inverse loop by reusing the same internal simulator for million-scale synthetic supervision and multi-signal set-level verification advances retrieval, leads distribution agreement, and sets new state of the art for database-free molecular identification on a single GPU. These results show the practical value of unified MS/MS modeling.

\section*{AI Use Statement}
Large language models (LLMs) were used during software engineering to assist with authoring and refactoring training, evaluation, and visualization scripts, and during manuscript preparation to assist with prose clarity, \LaTeX\ formatting, and consistency checks against experimental logs. All scientific hypotheses, architectural decisions, experimental protocols, numerical analyses, figures, references, and claims were independently verified by the authors through automated tests, RDKit chemical validation, and manual inspection of experimental results and primary sources. The authors take full responsibility for the entire content of this paper.

\section*{Impact Statement}
This work advances machine learning for automated small-molecule structure elucidation from tandem mass spectrometry, with potential benefits in clinical metabolomics, natural-product discovery, and environmental monitoring. Consolidating retrieval, simulation, and \emph{de novo} elucidation into a single self-contained checkpoint with moderate single-GPU memory requirements may simplify reproducible research deployment. As with all computational structure-annotation systems, predicted molecular identities for unknown chemical or biological samples should be verified against independent analytical standards prior to clinical, forensic, or regulatory decisions.

\bibliography{references}
\bibliographystyle{icml2027}

\newpage
\appendix
\onecolumn
\renewcommand{\thefigure}{A\arabic{figure}}
\setcounter{figure}{0}
\renewcommand{\thetable}{A\arabic{table}}
\setcounter{table}{0}

\section{Detailed Architecture, Parameter Breakdown, and Training Protocol}
\label{app:arch}

\subsection{Exact Parameter Inventory and Module Specifications}
\cref{tab:params} lists the exact active unique parameter breakdown of our unified UniMS checkpoint (input token embeddings and the causal language-modeling head are weight-tied over the 2,048-token BPE vocabulary, yielding 850,397,826 unique active parameters). Auxiliary base-encoder element-count and length heads remain active for formula-blind inference.

\begin{table}[h]
\centering
\caption{\textbf{Exact unique parameter breakdown of the unified UniMS checkpoint} (850,397,826 total unique parameters; rounded shares sum to 100.01\% due to rounding).}
\label{tab:params}
\vskip 0.05in
\resizebox{\textwidth}{!}{%
\footnotesize
\setlength{\tabcolsep}{5pt}
\begin{tabular}{@{}l r r l@{}}
\toprule
\textbf{Module} & \textbf{Parameters} & \textbf{Share} & \textbf{Detailed Architecture Specification} \\
\midrule
Spectrum Encoder (Base + Subformula Gate) & 190,463,329 & 22.40\% & 12L $\times$ 1024d (16h) Pre-RMSNorm SwiGLU Transformer ($|\Delta m/z|$ bias, $\le 128$ tokens) \\
\quad + \emph{SpecFP LoRA} (rank 64, $\alpha_{\mathrm{LoRA}}=128$) & 12,632,064 & 1.49\% & Task-routed adapter across all 12 spectrum layers for 4,096-d ECFP4 posterior $\hat{f}$ \\
Molecular Graph Trunk + Adapter (Base) & 202,619,137 & 23.83\% & 16L $\times$ 1024d (16h) Graphormer (SPD + bond-order bias, heavy-atom graph) \\
\quad + \emph{Sim LoRA} (rank 32, $\alpha_{\mathrm{LoRA}}=64$) & 8,421,376 & 0.99\% & Task-routed adapter across all 16 molecular layers for acquisition-sensitive fragmentation \\
Peak$\leftrightarrow$Atom MaxSim Retrieval Head & 526,337 & 0.06\% & L2-normalized 256-d late-interaction projection heads \\
Exact-Mass Fragment-DAG Simulator Head & 33,152,524 & 3.90\% & 6L $\times$ 512d (8h) DAG Transformer ($\le 3$ cuts, $\le 384$ frags, $\delta_H \in [-6, +6]$) \\
Causal AR SMILES Decoder (Trunk + Tied LM) & 402,099,217 & 47.28\% & 16L $\times$ 1024d (16h) RoPE + zero-init gated live-peak cross-attn + 2,048-BPE \\
Embedded \emph{UnifiedIsomerRanker} & 483,842 & 0.06\% & 2L $\times$ 128d (4h) permutation-equivariant Set-Transformer (92-d candidate features) \\
\midrule
\textbf{Total Unique Active Parameters} & \textbf{850,397,826} & \textbf{100.00\%} & \textbf{Single unified checkpoint across all four benchmarks} \\
\bottomrule
\end{tabular}}
\end{table}

\subsection{Decoding Mechanics, Unknown-Formula Solver, and 92-d Ranker Features}
\textbf{Multi-Density Querying and Feasibility Masking.}
To bridge the mismatch between binary oracle fingerprints used during pretraining and continuous uncertain posteriors $\hat{f} \in (0,1)^{4096}$ predicted from MS/MS spectra, UniMS constructs 16 complementary query views per spectrum: 15 binary top-$k$ thresholded views whose active-bit counts scale by multipliers spanning $[0.45, 1.35]$ around a training-fitted linear rule $k^*(H) = 1.244 H + 10.64$ (fitted on the first 8,000 unique training SMILES heavy-atom counts $H$), plus 1 continuous-probability view of $\hat{f}$. During decoding, vectorized fixed-vocabulary GPU lookup tables track remaining heavy-atom budgets per element against $F$, open parenthesis depth, and open ring-closure parity, preventing heavy-atom overflow at every step (yielding 64.98\% raw RDKit validity and 57.51\% raw exact-formula match across stochastic draws before deduplication). Known-F runs 512 multi-temperature draws plus $2 \times 16$ formula-constrained beams (544 nominal proposals); Unknown-F allocates 512 draws across up to 5 formula hypotheses (with a 16-draw floor per re-encoded hypothesis before proportional allocation) and runs $2\times 16$ beams for every hypothesis receiving $\ge 32$ draws (up to 672 nominal proposals).

\textbf{Internal Exact-Mass Unknown-Formula Solver.}
Under Unknown-F, the base spectrum encoder (with \emph{SpecFP LoRA} disabled) outputs soft element-count estimates that bound a constrained exact-mass enumeration around $(m_{\mathrm{pre}}, a)$ with tolerance $\max(0.01\,\mathrm{Da}, 15\,\mathrm{ppm})$, enforcing valence limits and non-negative integer RDBE. Up to Top-5 surviving hypotheses $F_h$ are then reweighted via $s_{\mathrm{head}}(F_h) + 2.0\,\mathrm{ExplInt}(S, F_h)$ (using subformula-explained non-precursor fragment intensity) and softmax-normalized at temperature $1.0$ to yield $p(F_h \mid S)$.

\textbf{Complete 92-Dimensional Feature Schema of \emph{UnifiedIsomerRanker}.}
For each spectrum, up to 32 deduplicated candidates (prioritizing exact-formula isomers) enter the 2-layer permutation-equivariant Set-Transformer ($d=128$, 4 heads). Each candidate $G_i$ is represented by exactly 92 candidate-only features with zero target leakage:
(1) \emph{22 base signals}: autoregressive log-probability, length-normalized log-probability, $\log(1+\text{sample count})$, number of distinct query views proposing $G_i$, beam indicator, exact-formula indicator, 4 fingerprint agreement metrics (Tanimoto, cosine, positive BCE, and composite fingerprint score), 3 Peak$\leftrightarrow$Atom alignment features (two symmetric MaxSim summary features and the fraction of heavy atoms with peak cosine $\ge 0.5$), 8 forward DAG simulation metrics (composite simulation score, cosine, JS similarity, precursor-excluded cosine, precursor-excluded JS, explained non-precursor intensity, unmatched major-peak intensity $>5\%$ TIC, and missing predicted intensity), and the formula-prior log-probability;
(2) \emph{2 availability flags}: finite indicators for online simulation and retrieval scores (missing scores beyond the Top-$K$ simulation shortlist are zero-filled and accompanied by availability flags);
(3) \emph{60 permutation-equivariant relational features}: for each of the 20 continuous base signals, within-shortlist z-score, gap to shortlist maximum, and midrank percentile (resolving ties equivariantly under arbitrary input permutations);
(4) \emph{8 consensus and spectrum-context features}: Tanimoto similarity to the AR Top-1 proposal, AR-softmax-weighted mean Tanimoto to all other pool isomers, $\text{[M+Na]}^+$ indicator, CE-availability indicator, scaled precursor $m/z$ ($m_{\mathrm{pre}}/1000$), scaled total candidate pool size $\log(1+N_{\mathrm{total}})/6$, Known-F flag, and Top-1 vs.\ Top-2 AR log-probability margin.
The residual gate is $g(\mathcal{C}) = 2\sigma(\mathrm{MLP}(\mathrm{maskedMean}(h)))$ (initialized to $0.5$) multiplying a zero-initialized residual projection $\Delta_\psi$, ensuring the ranker begins identically at the standardized AR baseline and learns smooth isomer-contrastive adjustments.

\subsection{Four-Stage Training Schedule, Parameter Freezing, and Hyperparameters}
Backbone stages (Stages 0--2) execute on 4$\times$NVIDIA A800-80GB GPUs in \texttt{bfloat16} with AdamW \citep{loshchilov2019adamw}, cosine learning-rate decay, and FlashAttention-2 \citep{dao2024flashattention2}; Stage 3 ranker training executes on a single A800 GPU. To make exact objective-to-parameter routing explicit across stages:
\begin{itemize}
\setlength{\itemsep}{2pt}
\item \textbf{Stage 0 (Molecular Prior):} The 16-layer causal SMILES Transformer (402.1M parameters) is pretrained on canonical 2D SMILES conditioned on oracle ECFP4 fingerprints and chemical formulas from our 20M-row holdout-disjoint molecular corpus.
\item \textbf{Stage 1a (Base Retrieval Trunks):} The base Peak-Set Spectrum Encoder, Molecular Graph Trunk, Peak$\leftrightarrow$Atom MaxSim head, and auxiliary formula-count/length heads are trained on 194,119 MassSpecGym training spectra (22,742 unique InChIKey-14 molecules), 222,573 holdout-disjoint supplementary GNPS spectra, and simulator-generated synthetic spectra using symmetric InfoNCE plus auxiliary formula/length losses. Once Stage 1a converges, both base trunks are frozen for all downstream stages.
\item \textbf{Stage 1b (\emph{Sim LoRA} \& Fragment-DAG Head):} Freezing every other parameter (leaving base retrieval, SpecFP, and AR untouched), only \emph{Sim LoRA} (rank 32 on the molecular graph trunk) and the 6-layer Fragment-DAG simulator head are calibrated across all adducts ($\text{[M+H]}^+$, $\text{[M+Na]}^+$) and unannotated-CE spectra with composite cosine, square-root cosine ($0.25$), Jensen--Shannon ($0.40$), and precursor-excluded cosine ($\lambda_{\mathrm{noPrec}}=0.25$) losses (challenge sampling multiplier $2.5$, CE dropout $0.10$, CE jitter $0.10$, atom dropout $0.10$, 8 epochs, $\text{lr}=10^{-4}$).
\item \textbf{Stage 1c (\emph{SpecFP LoRA} \& Fingerprint Bridge):} Freezing every other parameter (leaving base retrieval, simulation, and AR untouched), only \emph{SpecFP LoRA} (rank 64 on the spectrum encoder blocks), the subformula DAG bias, and the dedicated fingerprint bridge are calibrated with weighted binary cross-entropy ($25.0$), soft-Tanimoto ($2.0$), and cosine ($1.0$) losses (real-spectrum loss weight $0.65$, 6,000 steps).
\item \textbf{Stage 2 (Simulator-Supervised \emph{De Novo} Alignment):} Freezing the entire verifier (base spectrum encoder, molecular graph trunk, MaxSim head, adapters, and simulator head), the full 402.1M causal decoder with zero-initialized gated live-peak cross-attention is trained for 20,000 steps ($\approx 5.12\text{M}$ sampled draws from the 17.89M synthetic pool, global batch $256$) followed by mixed real-spectrum fine-tuning (1,500 steps, real-spectrum loss weight $0.35$, label smoothing $0.02$, \citealt{szegedy2016labelsmooth}, EMA decay $\min(0.998, (1+t)/(10+t))$).
\item \textbf{Stage 3 (Validation-Trained Ranker Embedding):} Freezing the entire 850M backbone, we generate Known-F candidate pools across the MassSpecGym validation split (6,006 spectra / 3,184 RDKit-canonicalized validation molecules, $\le 2$ spectra/molecule) and train only the 0.48M \emph{UnifiedIsomerRanker} via 5-fold molecule-grouped cross-validation ($\text{lr}=5\times 10^{-4}$, weight decay $2\times 10^{-2}$, exact-match listwise cross-entropy + $0.5\times$ graded Tanimoto-KL at inverse temperature $\tau=10.0$; \citealt{cao2007listnet}), selecting per-fold epochs by $\text{Top-1}+0.35\,\text{Top-10}+0.5\,\text{Tani@1}$, and merging Fold 1 (trained on 4,800 validation spectra, selected on 1,206) into the final checkpoint.
\end{itemize}

\section{Data Provenance and Zero-Leakage Protocol}
\label{app:provenance}

MassSpecGym v1.5 contains 194,119 training spectra (22,742 RDKit-canonicalized InChIKey-14 molecules; 9,289 Bemis--Murcko scaffolds), 3,184 canonicalized validation molecules (3,185 raw dataset keys), and 2,997 canonicalized test molecules (2,998 raw keys), with zero train--test InChIKey-14 overlap under its official $\text{MCES}\ge 10$ split. Every external and synthetic training resource (the 20,000,000-row molecular prior corpus, the 8,944,379 unlabeled molecules used to synthesize $\approx 17.89\text{M}$ exact-mass spectra, and 222,573 supplementary high-resolution GNPS spectra) is filtered by recomputing RDKit canonical 2D InChIKey-14 strings against all 6,185 MassSpecGym validation and test keys (covering both raw dataset and RDKit-canonicalized keys), confirming zero holdout overlap across all training files. Note that while exact-connectivity overlap is strictly zero across all external and synthetic corpora, MassSpecGym's $\text{MCES}\ge 10$ structural-distance separation applies natively to MassSpecGym's official train--test split rather than external unlabeled corpora. Ranker training strictly excludes all test-split records and enforces holdout InChIKey exclusion. All reported test tables and figures are produced by the same single unified checkpoint.

\section{Statistical Analysis and 5-D Stratification}
\label{app:stratification}

\begin{figure}[h]
\centering
\includegraphics[width=0.98\textwidth]{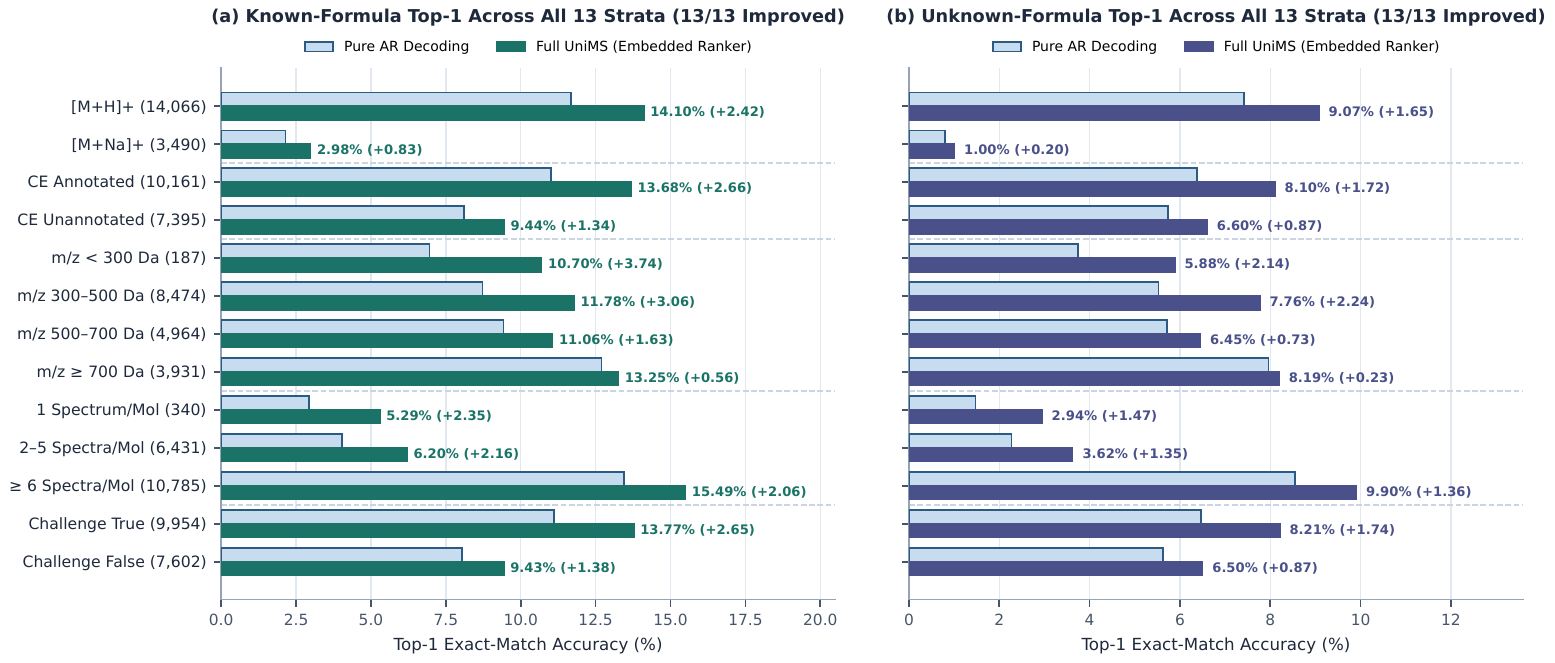}
\caption{\textbf{5-D stratified generalization across all 13 physical and dataset subgroups on 17,556 MassSpecGym test spectra.} Full UniMS (\emph{UnifiedIsomerRanker}) outperforms pure autoregressive decoding on 13/13 subgroups for both Known-F and Unknown-F.}
\label{fig:app_strata}
\end{figure}

We evaluate uncertainty over all 17,556 test queries using 5,000-resample molecule-cluster bootstrapping \citep{efron1994bootstrap} across the 2,997 unique test molecules and cluster-paired two-sided randomization tests over fixed Top-10 prediction lists. For structural edit distance, \cref{tab:denovo,tab:app_loo} report MCES@1 from the official evaluation (consistent within $0.01$ under single-threaded evaluation on Known-F: 12.44 / 12.10 / 11.79), while MCES@10 and its 5,000-resample cluster bootstrap CIs are computed over the same Top-10 predictions using the official Myopic MCES solver (5.0\,s CBC time limit parallelized across CPU workers, which is slightly conservative on borderline time-capped pairs: parallel MCES@1 = 12.58 / 12.21 / 11.91 Known-F and 17.99 / 17.43 / 17.57 Unknown-F). \cref{tab:ci_stats} reports official spectrum-weighted accuracy, MCES@10, molecule-macro averages, and paired randomization tests against pure AR ($p = 2.50\times 10^{-22}$ Known-F; $p = 2.15\times 10^{-15}$ Unknown-F); paired randomization tests against linear fusion are likewise significant ($p = 2.64\times 10^{-6}$ Known-F; $p = 1.35\times 10^{-3}$ Unknown-F). \cref{fig:app_strata} and \cref{tab:strata} further decompose performance across all five physical and dataset axes: \emph{UnifiedIsomerRanker} improves over pure AR on all 13 of 13 strata under both Known-F and Unknown-F (against linear fusion, it wins 13/13 Known-F and 12/13 Unknown-F, trailing slightly on Unknown-F precursor $m/z \ge 700$: 8.19\% vs.\ 8.42\%).

\begin{table}[h]
\centering
\caption{\textbf{Spectrum-weighted and molecule-macro \emph{de novo} performance, 95\% molecule-cluster bootstrap CIs (5,000 resamples) including MCES@10, and paired randomization tests against pure AR} on all 17,556 MassSpecGym test spectra.}
\label{tab:ci_stats}
\vskip 0.05in
\resizebox{\textwidth}{!}{%
\footnotesize
\setlength{\tabcolsep}{4.0pt}
\begin{tabular}{@{}l l c c c c c c@{}}
\toprule
\textbf{Setting} & \textbf{Method} & \textbf{Spec.\ Top-1 [95\% CI]} & \textbf{Spec.\ Top-10 [95\% CI]} & \textbf{MCES@10 [95\% CI] $\downarrow$} & \textbf{Mol-Macro Top-1 [95\% CI]} & \textbf{Mol-Macro Top-10} & \textbf{Paired $\Delta$Top-1 vs.\ AR ($p$)} \\
\midrule
\multirow{3}{*}{\textbf{Known-F}} & Pure AR ($\log P$) & 9.79\% [7.44, 12.26] & 19.16\% [15.96, 22.43] & 10.06 [9.59, 10.51] & 4.77\% [4.14, 5.44] & 11.44\% & --- \\
 & Linear Verifier & 10.82\% [8.48, 13.26] & 19.77\% [16.58, 23.01] & 9.91 [9.44, 10.36] & 5.85\% [5.16, 6.55] & 12.49\% & $+1.03$\,pp ($p = 5.31 \times 10^{-5}$) \\
 & \textbf{Embedded Ranker} & \textbf{11.89\% [9.49, 14.41]} & \textbf{20.35\% [17.16, 23.61]} & \textbf{9.75 [9.28, 10.19]} & \textbf{6.98\% [6.23, 7.77]} & \textbf{13.14\%} & $\mathbf{+2.10}$\,pp ($p = 2.50 \times 10^{-22}$) \\
\midrule
\multirow{3}{*}{\textbf{Unknown-F}} & Pure AR ($\log P$) & 6.11\% [4.45, 7.84] & 12.33\% [9.60, 15.25] & 14.16 [13.57, 14.76] & 2.71\% [2.24, 3.21] & 6.46\% & --- \\
 & Linear Verifier & 6.93\% [5.18, 8.75] & 12.59\% [9.87, 15.51] & 14.14 [13.53, 14.74] & 3.57\% [3.04, 4.13] & 6.99\% & $+0.83$\,pp ($p = 2.61 \times 10^{-7}$) \\
 & \textbf{Embedded Ranker} & \textbf{7.47\% [5.73, 9.25]} & \textbf{12.90\% [10.21, 15.78]} & \textbf{13.88 [13.29, 14.47]} & \textbf{4.08\% [3.52, 4.68]} & \textbf{7.49\%} & $\mathbf{+1.36}$\,pp ($p = 2.15 \times 10^{-15}$) \\
\bottomrule
\end{tabular}}
\end{table}

\begin{table}[h]
\centering
\caption{\textbf{Complete 5-D stratified performance across all 17,556 MassSpecGym test spectra.} \emph{UnifiedIsomerRanker} improves Top-1 accuracy over pure AR decoding across every adduct, collision energy, precursor mass, replicate-count, and challenge subgroup.}
\label{tab:strata}
\vskip 0.05in
\resizebox{\textwidth}{!}{%
\footnotesize
\setlength{\tabcolsep}{4.5pt}
\begin{tabular}{@{}l l r c c c c c c@{}}
\toprule
\multirow{2}{*}{\textbf{Axis}} & \multirow{2}{*}{\textbf{Stratum}} & \multirow{2}{*}{\textbf{$N$}} & \multicolumn{3}{c}{\textbf{Known-F De Novo}} & \multicolumn{3}{c}{\textbf{Unknown-F De Novo}} \\
\cmidrule(lr){4-6}\cmidrule(lr){7-9}
 & & & \textbf{AR Top-1} & \textbf{Ranker Top-1} & \textbf{Top-10 / Tani@1} & \textbf{AR Top-1} & \textbf{Ranker Top-1} & \textbf{Top-10 / Tani@1} \\
\midrule
\multirow{2}{*}{Adduct} & $\text{[M+H]}^+$ & 14,066 & 11.69\% & \textbf{14.10\%} & 23.48\% / 0.4209 & 7.42\% & \textbf{9.07\%} & 15.21\% / 0.3332 \\
 & $\text{[M+Na]}^+$ & 3,490 & 2.15\% & \textbf{2.98\%} & 7.77\% / 0.3066 & 0.80\% & \textbf{1.00\%} & 3.58\% / 0.2415 \\
\midrule
\multirow{2}{*}{Collision Energy} & CE Annotated & 10,161 & 11.02\% & \textbf{13.68\%} & 22.56\% / 0.4062 & 6.38\% & \textbf{8.10\%} & 13.83\% / 0.3177 \\
 & CE Unannotated & 7,395 & 8.10\% & \textbf{9.44\%} & 17.32\% / 0.3871 & 5.73\% & \textbf{6.60\%} & 11.62\% / 0.3111 \\
\midrule
\multirow{4}{*}{Precursor $m/z$} & $<300$\,Da & 187 & 6.95\% & \textbf{10.70\%} & 21.39\% / 0.3437 & 3.74\% & \textbf{5.88\%} & 12.30\% / 0.2659 \\
 & $300\text{--}500$\,Da & 8,474 & 8.72\% & \textbf{11.78\%} & 20.90\% / 0.3821 & 5.52\% & \textbf{7.76\%} & 14.02\% / 0.3077 \\
 & $500\text{--}700$\,Da & 4,964 & 9.43\% & \textbf{11.06\%} & 18.07\% / 0.3846 & 5.72\% & \textbf{6.45\%} & 9.85\% / 0.2921 \\
 & $\ge 700$\,Da & 3,931 & 12.69\% & \textbf{13.25\%} & 22.00\% / 0.4526 & 7.96\% & \textbf{8.19\%} & 14.35\% / 0.3619 \\
\midrule
\multirow{3}{*}{Replicates/Mol} & 1 spectrum & 340 & 2.94\% & \textbf{5.29\%} & 10.00\% / 0.3404 & 1.47\% & \textbf{2.94\%} & 5.29\% / 0.2739 \\
 & 2--5 spectra & 6,431 & 4.04\% & \textbf{6.20\%} & 12.24\% / 0.3500 & 2.27\% & \textbf{3.62\%} & 6.98\% / 0.2804 \\
 & $\ge 6$ spectra & 10,785 & 13.44\% & \textbf{15.49\%} & 25.52\% / 0.4287 & 8.54\% & \textbf{9.90\%} & 16.66\% / 0.3368 \\
\midrule
\multirow{2}{*}{Challenge Split} & In challenge & 9,954 & 11.12\% & \textbf{13.77\%} & 22.78\% / 0.4087 & 6.47\% & \textbf{8.21\%} & 14.01\% / 0.3200 \\
 & Outside challenge & 7,602 & 8.05\% & \textbf{9.43\%} & 17.17\% / 0.3844 & 5.63\% & \textbf{6.50\%} & 11.43\% / 0.3084 \\
\bottomrule
\end{tabular}}
\end{table}

\section{Bidirectional Synergy, Peak-Mismatch, and Cross-CE Stability Controls}
\label{app:synergy}

\begin{figure}[h]
\centering
\includegraphics[width=0.98\textwidth]{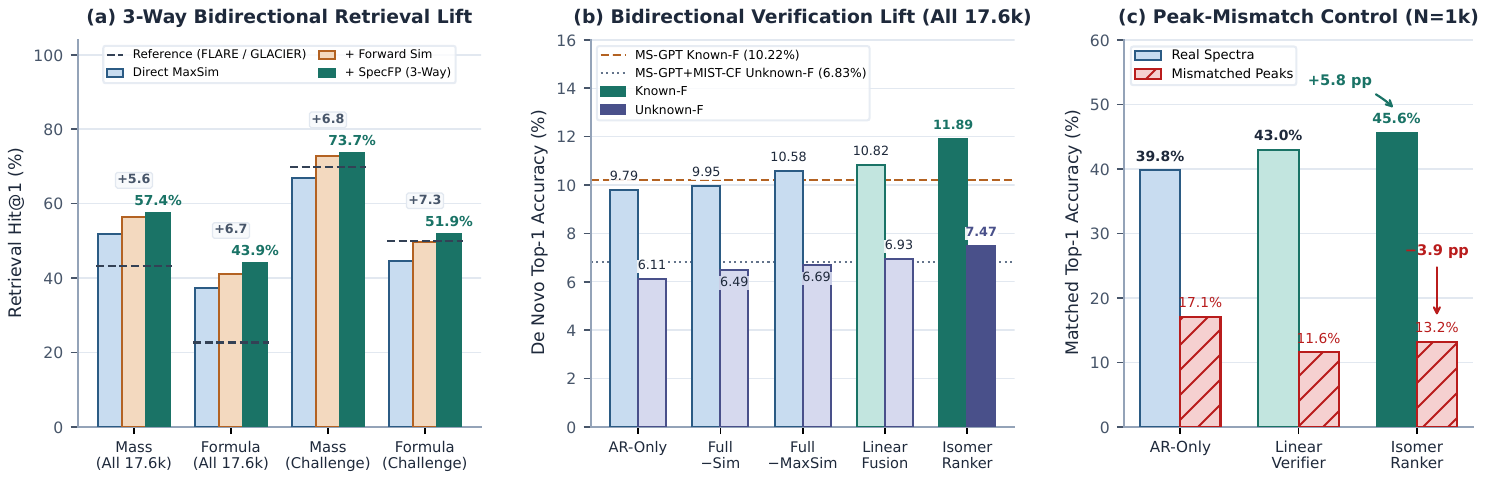}
\caption{\textbf{Bidirectional synergy across retrieval and \emph{de novo} verification, plus peak-mismatch control.} \textbf{(a)} Monotonic retrieval Hit@1 progression from Direct MaxSim $\to$ +Forward Sim $\to$ +SpecFP (3-Way) across all four benchmarks. \textbf{(b)} Leave-one-out ablation across all 17,556 test spectra confirming forward simulation as the strongest single removed verifier signal and showing the further leap from \emph{UnifiedIsomerRanker}. \textbf{(c)} Same-adduct peak-mismatch control ($N=1{,}000$ test prefix, 36 molecules) reversing verifier lift from $+5.8$\,pp intact to $-3.9$\,pp mismatched.}
\label{fig:app_synergy}
\end{figure}

\cref{fig:app_synergy} and \cref{tab:app_loo} quantify the contribution of each bidirectional verification signal on all 17,556 test spectra, together with our 1,000-spectrum same-adduct peak-mismatch stress test (\cref{tab:app_mismatch}) and cross-collision-energy retrieval stability analysis (\cref{tab:app_cross_ce}). Under linear fusion, removing internal forward simulation causes the largest Top-1 drop ($-0.87$\,pp Known-F, $-0.44$\,pp Unknown-F) and largest MCES@1 degradation, confirming that forward fragmentation predictions provide the strongest individual tie-breaker among formula-identical isomers. Under the peak-mismatch intervention (first 1,000 official test queries spanning 36 unique molecules; keeping the exact true chemical formula and sampling budget while replacing peaks with a different same-adduct test molecule's spectrum, median precursor $|\Delta m/z| = 14.0$\,Da), pool recall drops 58.2\% relative and verification flips sign ($+5.8$\,pp on intact spectra vs.\ $-3.9$\,pp Ranker / $-5.5$\,pp linear on mismatched peaks). We note that this stress test probes sensitivity to mismatched spectral evidence rather than strictly isobaric isomer swaps, and the intact-prefix subset exhibits higher baseline accuracy than the full test split.

\textbf{Empirical Cross-CE Retrieval Stability and Adapter-Toggle Exactness.}
To separate architectural preservation from empirical robustness across acquisition energies, we evaluate all 1,938 held-out MassSpecGym test molecules possessing both low-CE ($\le 20$\,eV, mean 18.31\,eV) and high-CE ($\ge 40$\,eV, mean 62.71\,eV) $\text{[M+H]}^+$ spectra (\cref{tab:app_cross_ce}). First, toggling \emph{SpecFP LoRA} on and off leaves the base spectrum-encoder peak embeddings identical ($\max |\Delta H_{\mathrm{spec}}| = 0.0$ across tested batches). Second, across a 44.4\,eV collision-energy shift, same-molecule low-vs-high-CE base representations maintain high pooled cosine similarity (0.7122 vs.\ 0.2964 for different molecules) and symmetric Peak$\leftrightarrow$Atom-space MaxSim (0.7039 vs.\ 0.4403 for the nearest-mass different molecule), achieving 44.53\% Top-1 and 66.41\% Top-5 cross-CE spectrum-to-spectrum self-retrieval across all 1,938 held-out molecules (vs.\ 0.05\% random Top-1 chance).

\begin{table}[h]
\centering
\caption{\textbf{Leave-one-out ablation of bidirectional verification signals on all 17,556 MassSpecGym test spectra.}}
\label{tab:app_loo}
\vskip 0.05in
\resizebox{\textwidth}{!}{%
\footnotesize
\setlength{\tabcolsep}{4.5pt}
\begin{tabular}{@{}l c c c c c c c c@{}}
\toprule
\multirow{2}{*}{\textbf{Scoring Configuration}} & \multicolumn{4}{c}{\textbf{Known-F (17,556 Test Spectra)}} & \multicolumn{4}{c}{\textbf{Unknown-F (17,556 Test Spectra)}} \\
\cmidrule(lr){2-5}\cmidrule(lr){6-9}
 & \textbf{Top-1 (\%)} & \textbf{Top-10 (\%)} & \textbf{Tani@1} & \textbf{MCES@1 $\downarrow$} & \textbf{Top-1 (\%)} & \textbf{Top-10 (\%)} & \textbf{Tani@1} & \textbf{MCES@1 $\downarrow$} \\
\midrule
Pure AR ($\log P$) & 9.79 & 19.16 & 0.3692 & 12.44 & 6.11 & 12.33 & 0.2949 & 17.90 \\
Linear Verifier $-$ Forward Simulation & 9.95 & 19.36 & 0.3769 & 12.30 & 6.49 & 12.45 & 0.3050 & 17.52 \\
Linear Verifier $-$ Peak$\leftrightarrow$Atom MaxSim & 10.58 & 19.67 & 0.3810 & 12.23 & 6.69 & 12.47 & 0.3061 & 17.47 \\
Linear Verifier $-$ SpecFP Posterior & 10.80 & 19.96 & 0.3855 & 12.12 & 6.84 & 12.67 & 0.3087 & 17.35 \\
Linear Verifier (All Signals) & 10.82 & 19.77 & 0.3866 & 12.11 & 6.93 & 12.59 & 0.3110 & \textbf{17.35} \\
\textbf{Embedded \emph{UnifiedIsomerRanker} (Full)} & \textbf{11.89} & \textbf{20.35} & \textbf{0.3982} & \textbf{11.79} & \textbf{7.47} & \textbf{12.90} & \textbf{0.3150} & 17.47 \\
\bottomrule
\end{tabular}}
\end{table}

\begin{table}[h]
\centering
\caption{\textbf{Same-adduct peak-mismatch control} on the first 1,000 official test queries (36 unique molecules, matched true formula and 512-draw budget).}
\label{tab:app_mismatch}
\vskip 0.05in
\resizebox{\textwidth}{!}{%
\footnotesize
\begin{tabular}{@{}l c c c c c@{}}
\toprule
\textbf{Condition ($N=1{,}000$)} & \textbf{Pool RawHit (\%)} & \textbf{AR Top-1 (\%)} & \textbf{Linear Top-1 (\%)} & \textbf{Ranker Top-1 (\%)} & \textbf{Ranker $\Delta$ vs.\ AR} \\
\midrule
Intact Real Spectra & 54.1 & 39.8 (Tani 0.574) & 43.0 & \textbf{45.6} (Tani \textbf{0.606}) & $\mathbf{+5.8}$\,pp \\
Mismatched Same-Adduct Peaks & 22.6 & 17.1 (Tani 0.325) & 11.6 & 13.2 (Tani 0.299) & $\mathbf{-3.9}$\,pp \\
\bottomrule
\end{tabular}}
\end{table}

\begin{table}[h]
\centering
\caption{\textbf{Cross-collision-energy retrieval stability and adapter-toggle exactness} across all 1,938 held-out MassSpecGym test molecules with both low-CE ($\le 20$\,eV, mean 18.31\,eV) and high-CE ($\ge 40$\,eV, mean 62.71\,eV) $\text{[M+H]}^+$ spectra.}
\label{tab:app_cross_ce}
\vskip 0.05in
\footnotesize
\begin{tabular}{@{}l c@{}}
\toprule
\textbf{Diagnostic Metric (Base Retrieval Mode, Adapters Disabled)} & \textbf{Observed Value} \\
\midrule
Adapter-toggle preservation ($\max |H_{\mathrm{spec}}^{\mathrm{base}} - H_{\mathrm{spec}}^{\mathrm{after\ LoRA\ toggle}}|$) & 0.0 \\
Same-molecule low- vs.\ high-CE pooled embedding cosine & 0.7122 (vs.\ 0.2964 diff.\ mol) \\
Same-molecule low- vs.\ high-CE symmetric token MaxSim & 0.7039 (vs.\ 0.4403 nearest-mass diff.\ mol) \\
Cross-CE self-retrieval across 1,938 molecules (Top-1 / Top-5) & 44.53\% / 66.41\% (random Top-1: 0.05\%) \\
\bottomrule
\end{tabular}
\end{table}

\section{Validation Ranker CV, Pointwise Control, and Unknown-Formula Cascade}
\label{app:unknownf}

\cref{tab:ranker_cv} reports 5-fold molecule-grouped validation CV on 6,006 spectra spanning 3,184 RDKit-canonicalized validation molecules ($\text{RawHit}=17.48\%$, zero test overlap; candidate pools generated by the base model prior to ranker training) alongside a parameter-matched, strictly candidate-independent pointwise residual MLP control (536,321 parameters; trained with the identical Fold-1 split and loss on all 28 single-candidate features: the 22 base AR/retrieval/simulation/fingerprint/formula signals, 2 availability flags, and 4 spectrum metadata flags, excluding all cross-candidate pool statistics and cross-candidate attention). Because each validation fold selects its best epoch on its held-out fold and Fold 1 (4,800 train / 1,206 selection) is merged into the final checkpoint, \cref{tab:ranker_cv} reflects grouped validation CV with fold-specific model selection rather than nested out-of-fold estimation. Validation linear fusion uses weights $(1.5, 0.4, 0.4, 0.25)$ in AR/MaxSim/Sim/FP order, whereas full-test linear fusion uses $(1.5, 1.0, 0.8, 0.8)$ plus $0.6$ standardized formula prior on Unknown-F.

Comparing the strictly pointwise control against \emph{UnifiedIsomerRanker} confirms both levels of gain cleanly: nonlinear scoring over single-candidate signals improves over fixed linear weights (+0.72\,pp Known-F Top-1, +0.18\,pp Unknown-F Top-1 under the stronger raw-$\log P$ residual baseline; standardized-AR residual reaches 11.35\% / 7.03\%), while incorporating cross-candidate comparison (within-pool relational contrast plus permutation-equivariant Set-Transformer attention with fewer parameters, 483,842 vs.\ 536,321) delivers consistent further gains across all 12 reported metrics on validation CV, Known-F test (+0.35\,pp Top-1, +0.20\,pp Top-10), and Unknown-F test (+0.36\,pp Top-1, +0.35\,pp Top-10).

\begin{table}[h]
\centering
\caption{\textbf{Grouped validation CV and candidate-independent pointwise MLP control vs.\ \emph{UnifiedIsomerRanker}} (6,006 validation spectra for 5-fold CV; Fold-1 single model evaluated across all 17,556 official test spectra). The pointwise MLP receives all 28 single-candidate signals without cross-candidate pool statistics or attention.}
\label{tab:ranker_cv}
\vskip 0.05in
\resizebox{\textwidth}{!}{%
\footnotesize
\setlength{\tabcolsep}{5pt}
\begin{tabular}{@{}l l r c c c c@{}}
\toprule
\textbf{Evaluation Split} & \textbf{Scoring Method} & \textbf{Params} & \textbf{Top-1 (\%) $\uparrow$} & \textbf{Top-10 (\%) $\uparrow$} & \textbf{Tanimoto@1 $\uparrow$} & \textbf{RawHit Conv.\ (\%) $\uparrow$} \\
\midrule
\multirow{4}{*}{Val 5-Fold CV ($N=6{,}006$)} & Pure AR ($\log P$) & --- & 5.48 & 12.17 & 0.3232 & 31.33 \\
 & Linear 4-Signal Verifier & --- & 6.34 & 13.24 & 0.3394 & 36.29 \\
 & Pointwise Residual MLP (28-d, No Set Context) & 536,321 & 7.36 & 13.87 & 0.3521 & 41.97 \\
 & \textbf{Embedded Set-Transformer (\emph{UnifiedIsomerRanker})} & \textbf{483,842} & \textbf{7.79} & \textbf{14.09} & \textbf{0.3637} & \textbf{44.57} \\
\midrule
\multirow{4}{*}{Test Known-F ($N=17{,}556$)} & Pure AR ($\log P$) & --- & 9.79 & 19.16 & 0.3692 & 43.51 \\
 & Linear Verifier & --- & 10.82 & 19.77 & 0.3866 & --- \\
 & Pointwise Residual MLP (28-d, Fold 1) & 536,321 & 11.54 & 20.15 & 0.3913 & 51.28 \\
 & \textbf{Embedded Set-Transformer (Fold 1)} & \textbf{483,842} & \textbf{11.89} & \textbf{20.35} & \textbf{0.3982} & \textbf{52.85} \\
\midrule
\multirow{4}{*}{Test Unknown-F ($N=17{,}556$)} & Pure AR ($\log P$) & --- & 6.11 & 12.33 & 0.2949 & 42.20 \\
 & Linear Verifier & --- & 6.93 & 12.59 & 0.3110 & --- \\
 & Pointwise Residual MLP (28-d, Fold 1) & 536,321 & 7.11 & 12.55 & 0.3100 & 49.17 \\
 & \textbf{Embedded Set-Transformer (Fold 1)} & \textbf{483,842} & \textbf{7.47} & \textbf{12.90} & \textbf{0.3150} & \textbf{51.61} \\
\bottomrule
\end{tabular}}
\end{table}

\textbf{Unknown-Formula Recall Cascade.}
Across all 17,556 official Unknown-F test spectra (zero external formula predictors): Top-5 exact-mass formula recall is 68.50\% (12,025 queries; off-formula raw hits $= 0.00\%$), followed by pool RawHit $= 14.47\%$ (2,540), Top-16 verification shortlist hit $= 12.95\%$ (2,274), strictly nested Linear Top-10 $= 12.59\%$ (2,210), and Linear Top-1 $= 6.93\%$ (1,217). Separately, \emph{UnifiedIsomerRanker} (scoring up to 32 candidates) achieves 12.90\% Top-10 (2,264 hits) and 7.47\% Top-1 (1,311 hits; 51.6\% RawHit conversion), compared to 6.11\% / 12.33\% for Pure AR.

\section{Extended Simulation Quadrants, Oracle Coverage, and Scope Notes}
\label{app:ablations}

\cref{tab:sim_quadrants} provides exact 4-decimal forward-simulation metrics across the three major official MassSpecGym test quadrants (17,553 of 17,556 spectra, excluding 3 non-challenge known-CE $\text{[M+H]}^+$ spectra; weighted aggregate cosine 0.4390, JS 0.4137; 42.6\,s total batched runtime).

\begin{table}[h]
\centering
\caption{\textbf{All-quadrant exact-mass forward simulation across the three major MassSpecGym test quadrants} (17,553 of 17,556 spectra).}
\label{tab:sim_quadrants}
\vskip 0.05in
\resizebox{\textwidth}{!}{%
\footnotesize
\setlength{\tabcolsep}{5pt}
\begin{tabular}{@{}l r c c c c c@{}}
\toprule
\textbf{Test Quadrant} & \textbf{$N$ Spectra} & \textbf{Cosine $\uparrow$} & \textbf{JS Sim.\ $\uparrow$} & \textbf{Cos (no-Prec) $\uparrow$} & \textbf{JS (no-Prec) $\uparrow$} & \textbf{Empty $\downarrow$} \\
\midrule
\texttt{simulation\_challenge} ($\text{[M+H]}^+$, CE known) & 9,954 & \textbf{0.5669} & \textbf{0.5447} & 0.5408 & 0.5145 & 0.0\% \\
$\text{[M+H]}^+$ (CE unannotated) & 4,109 & 0.2650 & 0.2343 & 0.2517 & 0.2218 & 0.0\% \\
$\text{[M+Na]}^+$ (all CE) & 3,490 & 0.2790 & 0.2512 & 0.2026 & 0.1881 & 0.0\% \\
\bottomrule
\end{tabular}}
\end{table}

\textbf{Oracle 3-Cut Fragment-DAG Enumeration Coverage.}
To distinguish fragment-enumeration ceilings from intensity-prediction error, \cref{tab:oracle_cov} computes the oracle cosine similarity and non-precursor TIC coverage achievable by exact-mass 3-cut bond-cleavage enumeration ($\le 384$ fragments, $\delta_H \in [-6, +6]$, 0.01\,Da scoring grid) across all 17,556 official test spectra. For small-to-medium precursor ions ($<500$\,Da across all adducts), deterministic 3-cut enumeration reaches 0.87--0.95 oracle cosine (73.0--86.1\% non-precursor TIC coverage); across adducts, $\text{[M+H]}^+$ reaches 0.7443 oracle cosine (60.90\% TIC) whereas $\text{[M+Na]}^+$ drops to 0.4969 (35.35\% TIC), and large ions $\ge 700$\,Da drop to 0.3852 (25.97\% TIC), demonstrating quantitatively that capped 3-cut enumeration itself, rather than solely intensity estimation, constitutes a major structural ceiling in those regimes.

\begin{table}[h]
\centering
\caption{\textbf{Oracle 3-cut Fragment-DAG coverage ceiling across all 17,556 MassSpecGym test spectra} (capped at $\le 384$ connected fragments, $\delta_H \in [-6,+6]$, 0.01\,Da scoring bins).}
\label{tab:oracle_cov}
\vskip 0.05in
\footnotesize
\setlength{\tabcolsep}{6pt}
\begin{tabular}{@{}l r c c c@{}}
\toprule
\textbf{Test Slice} & \textbf{$N$ Spectra} & \textbf{Oracle Cosine (All)} & \textbf{Oracle Cosine (No-Prec)} & \textbf{Non-Prec TIC Cov.} \\
\midrule
All Official Test Spectra & 17,556 & 0.6951 & 0.6713 & 55.82\% \\
\midrule
Adduct: $\text{[M+H]}^+$ & 14,066 & 0.7443 & 0.7256 & 60.90\% \\
Adduct: $\text{[M+Na]}^+$ & 3,490 & 0.4969 & 0.4522 & 35.35\% \\
\midrule
Precursor $m/z < 300$\,Da & 187 & 0.9490 & 0.9431 & 86.09\% \\
Precursor $m/z \in [300, 500)$\,Da & 8,474 & 0.8660 & 0.8450 & 73.03\% \\
Precursor $m/z \in [500, 700)$\,Da & 4,964 & 0.6394 & 0.6138 & 48.93\% \\
Precursor $m/z \ge 700$\,Da & 3,931 & 0.3852 & 0.3565 & 25.97\% \\
\bottomrule
\end{tabular}
\end{table}

\textbf{Simulator-Generated Supervision Progression.}
On the 3,016-spectrum validation panel, expanding retrieval training from MassSpecGym-only (47.48\% Mass / 38.49\% Formula Hit@1) to adding holdout-disjoint GNPS spectra lifted validation Hit@1 to 49.87\% / 39.52\%. Scaling further with the 17.89M exact-mass synthetic pool, full-adduct \emph{Sim LoRA}, and 3-way fusion produced our unified checkpoint reaching 57.44\% Mass / 43.94\% Formula Hit@1 on the full 17,556-spectrum test split (73.68\% / 51.94\% on \texttt{simulation\_challenge}).

\textbf{Scope Note on NPLIB1.}
Following \citet{bushuiev2024massspecgym} and \citet{kretschmer2025mces}, we prioritize MassSpecGym over NPLIB1 because NPLIB1 exhibits substantial train--test structural proximity (functioning largely as an in-distribution benchmark; \citealt{zhao2026msgpt}), whereas MassSpecGym enforces strict $\text{MCES} \ge 10$ out-of-distribution generalization.

\section{Single-GPU Efficiency Profiling and Extended Reranking Examples}
\label{app:cases}

\begin{figure}[h]
\centering
\includegraphics[width=0.98\textwidth]{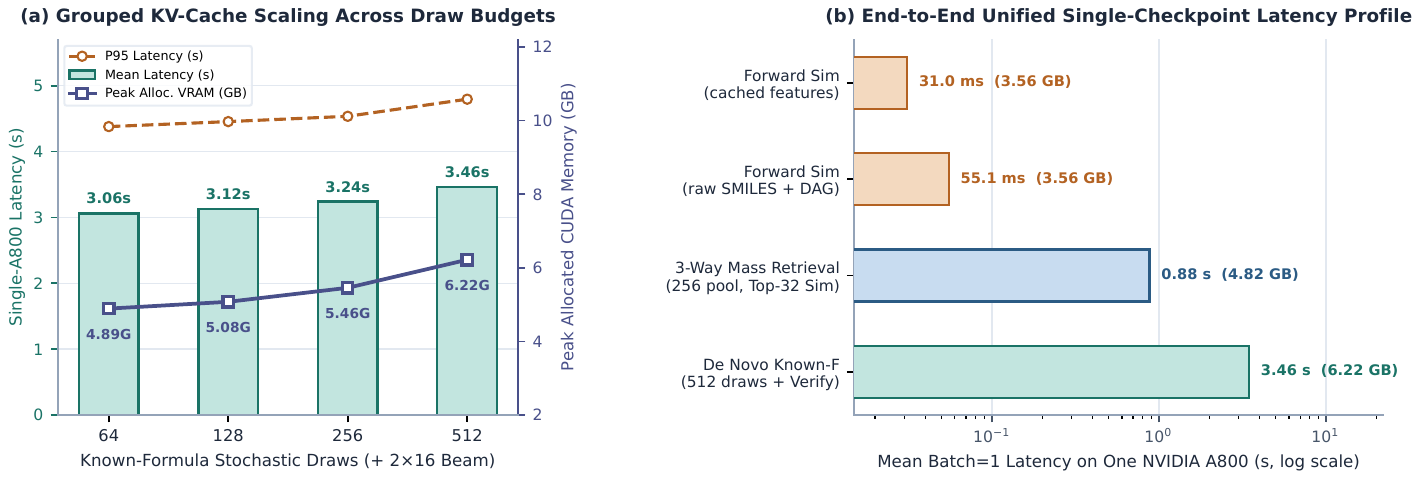}
\caption{\textbf{Single-A800 efficiency scaling and unified latency profile.} \textbf{(a)} Grouped KV-caching keeps Known-F latency nearly flat across an $8\times$ increase in stochastic draw budget ($3.06\,\text{s} \to 3.46\,\text{s}$, peak allocated CUDA memory $4.89 \to 6.22$\,GB). \textbf{(b)} End-to-end batch-size-1 latency across the profiled single-GPU tasks from one checkpoint.}
\label{fig:app_scaling}
\end{figure}

\cref{fig:app_scaling} and \cref{tab:latency} detail end-to-end batch-size-1 timings with GPU synchronization after 5 warmup queries on a single NVIDIA A800-80GB GPU (PyTorch 2.6); peak VRAM denotes peak allocated CUDA memory ($10^9$\,bytes). For the 3-way mass retrieval timing benchmark (256 sampled candidates, Top-32 online simulation), molecular projections, ECFP4 vectors, and RDKit molecule objects are prepared offline while Top-32 fragment extraction, forward simulation, spectral scoring, and fusion run online. Cached forward simulation measures the forward pass only; cross-attention keys/values are shared across stochastic draws while self-attention histories remain per draw. For Known-F \emph{de novo} at 512 draws, 48/50 timed queries evaluated all 24 verification candidates (the remaining 2 had 16 and 15 deduplicated candidates).

\begin{table}[h]
\centering
\caption{\textbf{Single-A800 (batch size 1) end-to-end latency and peak allocated CUDA memory} for UniMS ($N=200$ Simulation/Mass Retrieval, $N=50$ Known-F \emph{De Novo}).}
\label{tab:latency}
\vskip 0.05in
\footnotesize
\begin{tabular}{@{}l r r r r@{}}
\toprule
\textbf{Task / Budget} & \textbf{Mean} & \textbf{Median} & \textbf{P95} & \textbf{Peak Alloc.\ VRAM} \\
\midrule
Simulation (cached mol features) & 31.0\,ms & 29.0\,ms & 45.1\,ms & 3.56\,GB \\
Simulation (raw SMILES + online fragmentation) & 55.1\,ms & 52.8\,ms & 83.5\,ms & 3.56\,GB \\
3-Way Mass Retrieval (256 pool, Top-32 online Sim) & 0.88\,s & 0.75\,s & 1.59\,s & 4.82\,GB \\
\midrule
Known-F \emph{De Novo} (64 draws + $2\times 16$ Beam + Verify) & 3.06\,s & 3.02\,s & 4.38\,s & 4.89\,GB \\
Known-F \emph{De Novo} (128 draws + $2\times 16$ Beam + Verify) & 3.12\,s & 3.06\,s & 4.45\,s & 5.08\,GB \\
Known-F \emph{De Novo} (256 draws + $2\times 16$ Beam + Verify) & 3.24\,s & 3.16\,s & 4.54\,s & 5.46\,GB \\
\textbf{Known-F \emph{De Novo} (512 draws + $2\times 16$ Beam + Verify)} & \textbf{3.46\,s} & \textbf{3.38\,s} & \textbf{4.80\,s} & \textbf{6.22\,GB} \\
\bottomrule
\end{tabular}
\end{table}

\begin{figure}[h]
\centering
\includegraphics[width=0.98\textwidth]{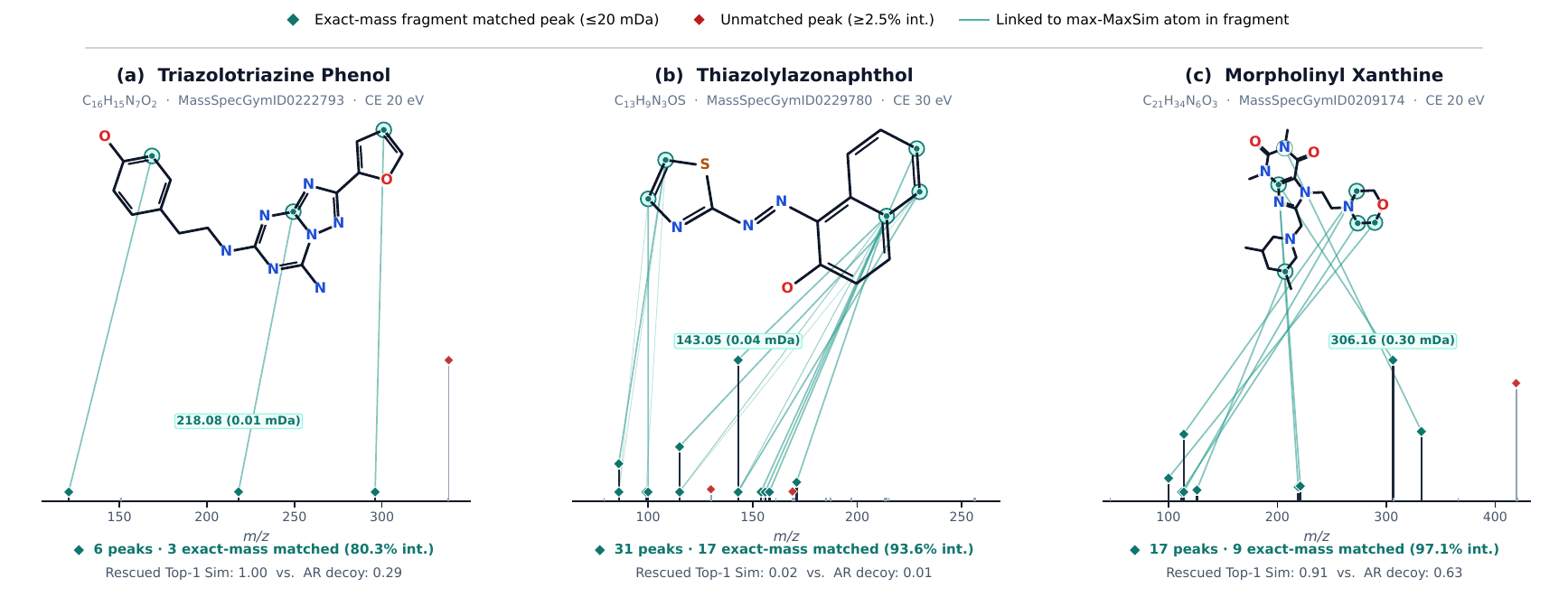}
\caption{\textbf{Three additional successful reranking examples from MassSpecGym test with Peak$\leftrightarrow$Atom alignment.} Same visualization protocol as \cref{fig:grounding} across three further chemical scaffolds (\texttt{MassSpecGymID0222793}, \texttt{0229780}, \texttt{0209174}).}
\label{fig:app_cases}
\end{figure}

\textbf{Extended Qualitative Reranking Examples (\cref{fig:app_cases}).}
Beyond \cref{fig:grounding} (curated from 268 eligible test cases passing 20\,mDa non-precursor TIC filtering), \cref{fig:app_cases} visualizes three additional held-out MassSpecGym reranking examples where pure AR initially favored same-formula decoys:
(a) \emph{Triazolotriazine Phenol} (\texttt{MassSpecGymID0222793}, $\mathrm{C_{16}H_{15}N_7O_2}$, 25 heavy atoms, 20\,eV): explains 80.3\% of non-precursor intensity with forward cosine 0.999 (precursor-dominated spectrum) vs.\ AR decoy 0.294, matching $m/z\;218.0785$ ($\mathrm{C_8H_8N_7O}^+$) with error $<0.009$\,mDa (0.038\,ppm);
(b) \emph{Thiazolylazonaphthol} (\texttt{MassSpecGymID0229780}, $\mathrm{C_{13}H_9N_3OS}$, 18 heavy atoms, 30\,eV): matches 17/31 peaks explaining 93.6\% of non-precursor intensity vs.\ 0.7\% for the AR decoy ($m/z\;143.05$ within $0.04$\,mDa);
(c) \emph{Morpholinyl Xanthine} (\texttt{MassSpecGymID0209174}, $\mathrm{C_{21}H_{34}N_6O_3}$, 30 heavy atoms, 20\,eV): explains 97.1\% of non-precursor intensity (0.0\% unmatched major-peak intensity above 5\% TIC; 2.9\% minor-peak residual) with forward cosine 0.913 vs.\ decoy 0.632 (25.9\% explained), matching $m/z\;306.1558$ ($\mathrm{C_{14}H_{20}N_5O_3}^+$) at $0.30$\,mDa.

\section{Limitations and Future Directions}
\label{app:limitations}

Several technical limitations bound current performance and suggest concrete directions for future work. First, under unknown-formula \emph{de novo} generation, exact-formula acceptance imposes an upstream ceiling determined by Top-5 exact-mass formula recall (68.50\% across all 17,556 test queries; \cref{app:unknownf}); integrating continuous mass-constrained decoding or expanding formula hypothesis budgets could recover part of the remaining 31.5\% miss rate. Second, as quantified by our oracle coverage analysis (\cref{tab:oracle_cov}), sparse fragmentation and the deterministic 3-cut / 384-fragment enumeration cap constrain both forward simulation and inverse verification on sodium adducts ($\text{[M+Na]}^+$: 0.4969 oracle cosine, 2.98\% Known-F Top-1) and high-mass precursors ($\ge 700$\,Da: 0.3852 oracle cosine); adaptive higher-order bond cleavage and adduct-specific rearrangement modeling are promising remedies. Third, MassSpecGym evaluates 2D bond connectivity (InChIKey-14) on positive-ion ESI MS/MS spectra, and external unlabeled pretraining and synthetic corpora are filtered for exact-connectivity disjointness rather than $\text{MCES}\ge 10$ distance separation (\cref{app:provenance}). Extending unified bidirectional modeling to negative-ion modes, multi-stage $\text{MS}^n$ fragmentation trees, cross-instrument calibration, confidence-calibrated abstention, and 3D stereochemical discrimination remains an important avenue for future research.

\end{document}